\documentclass[10pt]{article}
\usepackage[preprint]{tmlr}

\usepackage{amsmath,amsfonts,bm}

\def\eqref#1{equation~\ref{#1}}

\def\1{\bm{1}}

\DeclareMathAlphabet{\mathsfit}{\encodingdefault}{\sfdefault}{m}{sl}
\SetMathAlphabet{\mathsfit}{bold}{\encodingdefault}{\sfdefault}{bx}{n}

\DeclareMathOperator*{\argmax}{arg\,max}
\DeclareMathOperator*{\argmin}{arg\,min}

\usepackage{graphicx} 
\usepackage[dvipsnames]{xcolor}
\usepackage[normalem]{ulem}
\usepackage{amsmath}
\usepackage{amssymb}
\usepackage{hyperref}
\usepackage[capitalise, noabbrev]{cleveref}
\usepackage{csquotes}
\usepackage{algorithm}
\usepackage{algpseudocode}
\usepackage[margin=1.4in]{geometry}
\usepackage{natbib}
\usepackage{booktabs} 
\usepackage{url}

\newcommand{\sox}{\ensuremath{\bar{x}}}
\newcommand{\soz}{\ensuremath{\bar{z}}}

\title{Linked flows -- accelerating flow matching using instantaneous transformations}

\author{\name Jed Homer \email jed.homer@physik.lmu.de  \\ 
\addr University Observatory, Ludwig-Maximilians-Universität, Faculty for Physics, Scheinerstr. 1, 81677 München, Deutschland. \\
\addr Excellence Cluster ORIGINS, Boltzmannstr. 2, 85748 Garching, Deutschland. \\
\addr Munich Center for Machine Learning (MCML).
\AND 
\name Nils Sch\"oneberg \email N.Schoeneberg@lmu.de \\ 
\addr University Observatory, Ludwig-Maximilians-Universität, Faculty for Physics, Scheinerstr. 1, 81677 München, Deutschland. \\
\addr Excellence Cluster ORIGINS, Boltzmannstr. 2, 85748 Garching, Deutschland.}

\def\month{11}  
\def\year{2026} 
\def\openreview{\url{https://openreview.net/forum?id=XXXX}}

\date{}

\usepackage{lastpage}

\begin{document}

\maketitle

\begin{abstract}
    Flow matching boasts many advantages over traditional normalizing flows, but still requires expensive evaluations of differential equations for sample generation. We propose a novel framework called \texttt{linked flow}, which after an initial pre-training setup allows for fast and accurate one-step generation of new samples distributed like the original data, as well as density estimation. This is enabled by directly linking data and latent samples by solving a straightforward optimal transport problem. We present an implementation of the \texttt{linked flow}, showing that it outperforms traditional flow matching approaches both in speed and accuracy by at least an order of magnitude.
\end{abstract}

\section{Introduction}

A great deal of the last decade of research on generative models has focused on the efficient training of continuous normalizing flows (CNFs). This is in parallel to the rise of diffusion models \citep{rombach2022ldm, karras2022edm, nichol2021improved, song2021ddim, song2021score_sde, song2019ncsn, kingma2021variational, ho2020ddpm, sohl-dickstein2015nonequilibrium} which have revolutionized the field by virtue of their compute scaling\footnote{To put it concretely, these models use only a single network conditioned on a continuous time variable to transport data, as opposed to stacks of neural networks in traditional normalizing flows.} and sample quality \citep{dhariwal2021diffusion}. Continuous-time generative models have been successfully applied in computer vision \citep{polyak2025moviegencastmedia, rombach2022ldm, labs2025flux1kontextflowmatching}, language modeling \citep{lou2024discretediffusionmodelingestimating, fs-dfm, lee2026flowmaplanguagemodels}, and protein structure prediction \citep{abramson2024accurate}.

A more recent direction in generative modeling, termed flow matching, proposes to link two distributions by generating a probability flow from one distribution to another \citep{lipman2023flowmatching, liu2022rectifiedflow}. Sampling in one (latent) probability space then allows sampling in the other (data). Whilst flow matching shows promising results and increases the sample quality of interpolant-based generative modeling, questions still remain as to how the slow and expensive sampling can be accelerated, since the generation of each new sample involves solving an ordinary differential equation along curved sampling trajectories induced by the learned velocity. Additionally, as explored in \cite{albergo2023buildingflows} and \cite{albergo2023stochasticinterpolants}, the question of the optimal form of probability paths remains unanswered. Many approaches to one-step models exist such as consistent diffusion \citep{song2023consistencymodels, geng2024consistencymodelseasy, lu2025simplifyingstabilizingscalingcontinuoustime} and consistency flow-matching \citep{yang2024consistencyflowmatchingdefining}, rectified flow-matching \citep{liu2022rectifiedflow}, mean flow-matching \citep{geng2025meanflowsonestepgenerative} and split mean flow-matching \citep{guo2025splitmeanflowintervalsplittingconsistency}, shortcut models \citep{frans2025stepdiffusionshortcutmodels}, rectified diffusion \citep{rectifieddiffusion}, distillation of pre-trained models \citep{sauer2023adversarialdiffusiondistillation}, and more recently, encoding on a sphere \cite{2026arXiv261002208Y,2026arXiv260215030Y}. We discuss the advantages and disadvantages of our approach compared to these in \cref{ssec:beyond_flowmatching}.

In this paper we define a new generative model in which samples from the latent distribution $z$ and the target distribution $x$ are directly linked, enabling the prediction of a transformation $x(z)$ that generates the desired probability density matching. Instead of letting samples flow along the sampling path by solving an ordinary differential equation, we can directly project the sample from the latent to the target space within a single pass through the transformation. In other words, our method collapses the continuous-time process of continuous flows, diffusion and flow matching models by learning a direct transformation between two arbitrary distributions. This direct map is learned by separating two tasks that are inherent to a flow matching model: first, the proper matching of samples in the latent and target distributions, and second, finding the transformation from one space to the other that generates the desired transformation of probability densities. We then solve the first task with an optimal transport algorithm, using a one-step forward model for the other. Due to the simplicity of our approach, the density estimation under our model is more accurate than flow matching, which we show.

We first review the continuous-time based paradigm of generative models in \cref{sec:literature}, then we introduce the mathematical details of our method in \cref{sec:method}, and demonstrate the performance and scalability of our method in a set of experiments in \cref{sec:experiments}. Finally, we discuss limitations and conclusions in  \cref{sec:limitations,sec:conclusions}, respectively. An implementation of our approach and the code to reproduce all figures and tables in this paper are publicly available at the following link: \url{www.github.com/homerjed/linked\_flows}.

\section{Related work} \label{sec:literature}

In this section we shortly discuss the paradigms inherent to continuous normalizing flows and flow matching, as well as recent attempts to move beyond it. In particular, the goal we are setting out to solve is to generate new samples that are subject to the same distribution as an original sample of data. First, we set up some basic notation in \cref{ssec:notation}, and then move to the related definitions for continuous normalizing flows in \cref{ssec:cnf} and flow matching in \cref{ssec:fm}, and advanced approaches from the recent literature in \cref{ssec:beyond_flowmatching}.

\subsection{Problem setup} \label{ssec:notation}
For this work we will generally consider two spaces of samples, the data space $X$ and the latent space $Z$. Note that in principle these two assignments are arbitrary as for example transformations between two sets of data can also be considered. However, in most problems solved by the methods considered here, the problem statement typically involves a data set $\mathcal{X} \subset X$, whereas an auxiliary latent space set $\mathcal{Z} \subset Z$ is constructed in order to aid the respective task. Indeed, one of the more important tasks is to draw new samples from the same probability distribution $p(x)$ (with $x\in X$) from which the data set $\mathcal{X}$ was drawn. In particular, we write
\begin{equation}
    x_i \sim p(x) 
\end{equation}
for each sample $i\in [1,\ldots,N]$ that is in the dataset $x_i \in \mathcal{X}$. We denote the dimension of $X$ simply as $D$. Then the task of a generative model is to generate new data $\mathcal{X'}$, the distribution of which should be as close as possible to that of the original data.

If we can find a mapping $T^*: z \to x^*(z)$ such that 
\begin{equation}
    p(x^*(z)) = p(z) \cdot \det \left[\frac{\partial z}{\partial x^*}\right] \stackrel{!}{=}p(x)
\end{equation}
then drawing new samples $z_i \sim p(z)$ and transforming them via $x^*(z_i)$ generates the desired new samples $x^*(z_i) = x'_i   \in \mathcal{X'}$ that are distributed according to $p(x)$, defining a generative model. In practice, therefore, the task of finding a generative model for data generated from a probability distribution $p(x)$ can be seen as the task of finding a suitable mapping $T^*$ for a given $p(z)$. 

Finding this mapping $T^*$ is in general a difficult task, though in specific cases simple solutions exist, see \cref{ssec:cdf_matching}. Generally, it is easier to find a mapping $T : z\to\hat{x}(z)$ that bijectively maps a latent space set of samples $\mathcal{Z}$ to the data set $\mathcal{X}$, which typically will be a good approximation of the true mapping $T^* : z \to x^*(z)$\,. Naturally we expect that $T \to T^*$ as $N\to \infty$. For the map to be bijective, we require that $|\mathcal{Z}| = |\mathcal{X}| = N$.

\subsection{Continuous normalizing flows}\label{ssec:cnf}

A continuous normalizing flow \citep{neuralodes, ffjord} is a transformation $T$ from a latent space $Z$ to a data space $X$ that is generated by a continuous velocity field $v_t(\psi, t)$. In particular, any sample $z$ from the latent space can flow along a differential equation 
\begin{equation}
    \frac{\partial \psi_t}{\partial t} = v_t(\psi_t,t)\label{eq:diffeq_flow}
\end{equation}
such that
\begin{equation} \label{eq:flow_psi_t}
    \psi_t = z + \int_0^t v_t(\psi_s, s) \mathrm{d}s~.
\end{equation}
The final transformation is then simply $T: z \to \hat{x}(z) = \psi_\mathcal{T}$, where $\mathcal{T}$ is some fixed \enquote{time} $t$ -- for simplicity we set here $\mathcal{T}=1$. 

In practice, the transformation $T: z \to \hat{x}(z)$ is chosen to maximize the log-likelihood of the data, given as
\begin{equation} \label{eq:p_x_CNF}
    \mathcal{L} = \sum_i^N \log p_T(x_i)
\end{equation}
where $p_T(x) = p(z)\cdot \det \left[\frac{\partial z}{\partial \hat{x}}\right]$\, is the transformed probability distribution.

One key advantage of the continuous flow is that the transformation of probability can be computed explicitly using the flow field $v_t(\psi_t,t)$ via\footnote{Consider a region $\Omega(t) \subset X$ that has the special property that its border is co-moving (i.e. any point $\psi$ on the border obeys \cref{eq:diffeq_flow}). It is then straightforward to argue that no point can cross from inside to outside that boundary or vice versa (due to the deterministic nature of the ODE and the corresponding Picard-Lindelöf theorem \cite{EmilePicard1893}). Then, we have $\mathrm{d}P_\mathrm{\Omega(t)}/\mathrm{d}t = 0$, where $P_\mathrm{\Omega}$ denotes the probability mass within the region $\Omega$. We then simply find $0 = \frac{\mathrm{d}}{\mathrm{d}t}P_\mathrm{\Omega(t)} =\frac{\mathrm{d}}{\mathrm{d}t} \int_{\Omega(t)} \rho(x,t) \mathrm{d}x = \int_{\Omega(t)} \frac{\partial \rho(x,t)}{\partial t} \mathrm{d}x + \int_{\partial \Omega(t)} \rho(x,t) \cdot \frac{\partial x}{\partial t} dS$ using Reynold's transport theorem, which can be converted back to a volume integral using Gauss' divergence theorem as $0 = \int_{\Omega(t)} \frac{\partial \rho(x,t)}{\partial t} \mathrm{d}x + \int_{\partial \Omega(t)} \rho(x,t) \cdot \frac{\partial x}{\partial t} dS = \int_{\Omega(t)} \left(\frac{\partial \rho}{\partial t} + \nabla_x (\rho \frac{\partial x}{\partial t})\right)$. Since the volume element was arbitrary, we get $\frac{\partial \rho}{\partial t} + \nabla_x (\rho \frac{\partial x}{\partial t})=0$, which after dividing by $\rho(x,t)$ gives the desired result.}
\begin{align}
    \log p(\hat{x}(z)) &= \log p(z) - \int_{t=0}^{t=1} \text{d}s \; \left[\nabla_{\psi_s}\cdot v_\phi(\psi_s, s)\right]~,\label{eq:cont_flow_prob}
\end{align}
where in this case $p_T(x) = p(\hat{x}(\hat{z}(x))$, where $\hat{z}(x)$ is some sample generated in the latent space through solving the flow ODE of \cref{eq:diffeq_flow} backwards. The Jacobian term in this equation can be approximated in a computationally efficient manner by Hutchinson trace estimation \citep{song2021score_sde}. In this work, we only compare to our method to exact density estimation. 

For any field $v_t(\psi_t, t)$ it is therefore possible to
\begin{enumerate}
  \item sample $z$ and generate $\hat{x}(z)$. This involves solving the required ODE for any sample to be generated.
  \item compute the likelihood of a data point $x$ with respect to the latent distribution $p(z)$ by computing $p(\hat{z}(x))$ through a backward solve of the ODE. This can be useful for example for outlier detection.
  \item generate a density estimate $p_T(x)$ for any point in the data space.
\end{enumerate}
These three advantageous properties have resulted in continuous normalizing flows (and their discrete counterparts, e.g. Masked Autoregressive Flows \citealt{mafs}) to be widely adopted.

In order to parameterize the flow velocity field $v(\psi_t, t)$, typically some kind of machine learning model is employed, for example via a multi-layer perceptron with input $\psi_t$ conditioned on~$t$. In such a case we can write $v_\phi(\psi_t,t)$ to highlight that the velocity field is being generated by a model with parameters $\phi$. These can be tuned to maximize the data likelihood 
\begin{equation}
    \phi^* = \argmax_\phi \sum_i^N \log p_{T(\phi)}(x_i)
\end{equation}
with $T(\phi)$ simply being the specific continuous flow generated by $v_\phi(\psi_t, t)$.

Note that for a CNF, the distribution $p(z)$ can in principle be arbitrary. The main advantage of a multivariate-normal $p(z)$ (typically with unit variance and zero mean) is that the probability density function is known analytically (hence allowing a more simple propagation of probabilities), is easy to sample from, and infinitely differentiable --- introducing no artificial \enquote{kinks} in the transformation $\hat{x}(z)$.

The main downside of the CNF solution is that samples $\hat{x}(z)$ are typically expensive to calculate as the ODE solver must solve for a non-linear path, possibly in a high-dimensional space. This often results in the requirement of multiple function evaluations and non-linear solvers. However, in low-dimensional settings continuous flows are advantageous for simulation-based inference (SBI) problems \citep{SBI, DELFI} due to their exact likelihood estimates (with an unconstrained change-of-variables).

During the maximum-likelihood training of the CNF, the entire flow path must be simulated for each data point in order to train the flow, which is computationally expensive. The main expense being due to the calculation of the divergence (i.e. the trace of the Jacobian) of the flow velocity $v_\phi(\psi_t, t)$ for \cref{eq:cont_flow_prob} across the entire time span $t\in[0, 1]$. Even if we changed the objective to the norm\footnote{We write $\|x\|$ for the norm of x, which is typically the L2-norm (e.g. in our examples), but we remain agnostic about which norm to employ for the given problem.} of $||\hat{x}(z_i) - x_i||$\,, the evaluation speed downsides discussed above still persist, and the loss needs to still be back-propagated through the ODE (for example using adjoint methods).

\subsection{Flow matching}\label{ssec:fm}

Flow matching \citep{lipman2023flowmatching, liu2022rectifiedflow, albergo2023buildingflows} is a method for efficient training of continuous normalizing flows \citep{ffjord}. The idea is that the construction of the velocity field $v(\psi,t)$ can be strongly simplified if we use analytical arguments to determine an optimal velocity field $v_t^*(\psi_t, t)$ and simply train to predict that. In such a case, we use a machine learning technique (such as a multi-layer perceptron) to create a parameterized $v_\phi(\psi_t, t)$ and train the parameters $\phi$ to minimize a loss term like
\begin{equation}
     \|v_\phi(\psi_t, t) - v_t^*(\psi_t,t)\|,
\end{equation}
This loss is naturally averaged over all trajectories $\psi_t$ and times $t$. The simplest choice (also in terms of evaluation speed) of trajectories from $\mathcal{Z}$ to $\mathcal{X}$ are simply straight paths between the samples. In such a case 
\begin{equation}
    v_t^*(\psi_t, t) = x - z,
\end{equation}
for any path along the linear interpolant $x_t = z + (x - z) t$, i.e. for any point where $\psi_t = x_t$ for any combination of $x_i$ and $z_i$ samples. While this method still requires the solution of an ODE for each generated new sample $x' = \hat{x}(z)$ according to the same flow \cref{eq:flow_psi_t}, the training for $v_\phi$ can be done along the linear interpolant paths and requires no further backpropagation through an ODE. 
The corresponding network optimization can then be formally written as
\begin{equation}
    \phi^* = \argmin_\phi \mathbb{E}_{t, x, x_t}\bigg [ \big \|v_\phi(x_t, t) - v_t^*(x_t,t) \big \| \bigg ],
\end{equation}
where $\mathbb{E}_y$ denotes the expectation value over realizations of some stochastic variable(s) $y$. The time $t$ in this expectation is typically drawn from a uniform distribution $t\sim\mathcal{U}(0, 1)$.

Notably the generation of samples by the induced $T(\phi): z \to \hat{x}(z)$ requires an ODE solver to approximate the curved path defined by the neural network (which in itself approximates the ground truth marginal velocity field). Therefore, the produced samples are subject to two different types of approximation error. Motivated by this, and by the observation of the ordering property of the generated velocity field, we propose our method in \cref{sec:method}. A recent series of papers intends to simplify and expedite the sampling process of flow matching models, which we discuss further below in \cref{ssec:beyond_flowmatching}.

\subsection{Towards one-step generative models}\label{ssec:beyond_flowmatching}

The paths $\psi_t$ associated with the marginal velocity field $v^*(\psi_t,t)$ of the flow can be straightened or a sampling routine can be defined where only a single step is required (as opposed to traversing the whole path). In this paper we show that either requirement can be subverted by defining a one-step generative model in the first place. 

Consistency flow matching \cite{yang2024consistencyflowmatchingdefining} constructs piecewise straight paths that are approximating a desired continuous flow velocity field. Shortcut models \citep{frans2025stepdiffusionshortcutmodels} require two consistency constraints during training, by virtue of the conditioning on separate times along the path, in order to implement one-step sampling. It is extremely sensitive to the exponential moving-average factor associated with the consistency network, and still requires multiple evaluations of the forward model. Mean flow-matching \citep{geng2025meanflowsonestepgenerative} attempts to generate direct paths from latent to data space, in this case by learning the \textit{average} velocity over the full path. In order to traverse the path in one step (during training or inference) they require the derivative of the average velocity to connect the instantaneous velocity to the average velocity. This requires a Jacobian-vector product of the average velocity evaluated at the instantaneous velocity and the end points of the time-span. Whilst \cite{guo2025splitmeanflowintervalsplittingconsistency} remove the Jacobian-vector product, their approximation is piecewise - which does not avoid the issue of curved paths.

Ideologically the closest to our approach are rectified flows or diffusions, e.g. \cite{liu2022rectifiedflow} and \cite{rectifieddiffusion}. However, the rectification changes the target (data) samples, and therefore any inaccuracy induced by the initial flow is by definition kept in the rectified version thereof. While this then allows the model to draw straight paths, this both requires the training of a full flow model in the initial step, and preserves that model's inaccuracies (and potentially accrues additional inaccuracies) in further steps. The method we propose uses the actual underlying dataset $\mathcal{X}$ as the target and does not require any iterative training or an initial flow model. Distilled flow maps \citep{boffi2025buildconsistencymodellearning} propose to directly the solution of the integrated flow -- termed the \textit{flow map} -- to improve the efficiency in sampling flow- and diffusion-based models. In doing so, the same underlying curved path is solved more efficiently, but also generating some error from the ODE solution. We compare our results to the flow map approach in \cref{app:flowmap}.

Optimal transport solutions like \cite{tong2024improvinggeneralizingflowbasedgenerative} and \cite{pooladian2023multisampleflowmatchingstraightening} do order the samples in a similar manner as we do (see \cref{ssec:ordering}), but still construct flow maps and follow the corresponding ODE for sample generation.

Solutions that promise one-step generation (of images, for example) include latent space models, variational auto-encoders \cite{vaes}, or generative adversarial networks \cite{gans}, or the recently proposed SphereEncoder \cite{2026arXiv260215030Y,2026arXiv261002208Y}, where the latent space is enforced to be the surface of a hypersphere. The generated samples in these cases are not ensured to carry the same probability distribution as the original data; which is crucial for the SBI application we have in mind for the method we introduce below -- therefore, these kinds of models are designed for a different application.

\section{Method} \label{sec:method}

In this section we describe our \texttt{linked flow} approach, and an implementation. In \cref{ssec:cdf_matching} we describe a motivation in a one-dimensional example case and we motivate the \texttt{linked flow} approach more generally in \cref{ssec:linked_flow}. In \cref{ssec:ordering} we describe obstacles that arise in higher dimensions and how those can be overcome, summarizing the final algorithm in \cref{ssec:complete}.

\subsection{CDF matching} \label{ssec:cdf_matching}

It is well known that in one dimension the transformation $T^*: z \to x^*(z)$ can be computed analytically if $p(x)$ and $p(z)$ are known. In such a case the cumulative distribution function $F_x(x) = \int_{-\infty}^{x} p(x') \mathrm{d}x'$ has the important property that
\begin{equation}
    F_z(z) = F_x(x) = F_x(x^*(z)),
\end{equation}
which allows us to deduce that the optimal transformation in this case is simply
\begin{equation}
    x^*(z) = F_x^{-1}(F_z(z)),
\end{equation}
This is the CDF matching transformation, which by definition is the optimal transformation in the one-dimensional case.

The motivating question for the line of research in this work is: What prevents us from simply directly learning the transformation $x^*(z)$ from the data? If we construct a transformation $u_\phi(z)$ using a machine learning technique (e.g. Gaussian Process, multi-layer perceptron, etc.), that is as close as possible to $x^*(z)$ by finding some optimal parameters $\phi^\mathrm{best}$, then such a transformation should also generate samples $x'_i = u_{\phi^\mathrm{best}}(z_i)$ that are distributed close to $p(x)$. The advantage of finding directly the optimal transformation $u_{\phi^\mathrm{best}}(z)$ rather than a continuous flow that approximates such a transformation is that both training and sampling are reduced to single forward passes through the transformation as opposed to solving an ODE that possibly requires multiple forward passes through $v_\phi(\psi_t,t)$.

The answer to this question is that a random latent sample $z$ cannot possibly hold any information about a random realization of the data $x$. While this is true, note that we are training on finite realizations $\mathcal{X}$ and $\mathcal{Z}$. The latent sample $z_i$ can contain information about the data point $x_i$ precisely through the index $i$. In particular, a sufficiently complex forward model could learn to project an arbitrary $z$ onto an index map $\hat{\imath}(z)$ which it could then project onto samples~$\hat{x}(\hat{\imath}(z))$; at least for all samples $z_i$ and corresponding $x_i$ this would generate reasonable results. The difficulty for such a forward model is solely that $\hat{\imath}(z)$ for an arbitrarily ordered latent set $\mathcal{Z}$ is very hard to model, and similarly for the transformation $\hat{x}(i)$. Instead, we could choose to sort the samples to obtain a sorted/paired set of $\mathcal{\bar{Z}}$ and $\mathcal{\bar{X}}$. For these paired sets it is indeed relatively straightforward to train networks to predict $\hat{\imath}(\bar{z})$ and $\hat{x}(i)$ or its composition $\hat{x}(\hat{\imath}(\bar{z}))$. Note that these maps are \textit{precisely} the CDF-matching maps. Indeed, $\hat{\imath}(\bar{z})$ is (approximates) $F_z(z)$ and $\hat{x}(i)$ is (approximates) $F_x^{-1}(q)$ once we rescale the indices from $i$ to $q=i/N$. We note that the \textit{ordering} of the latent and data samples is what allows a comparatively \emph{simple} model to approximate the transformation $x^*(z)$.

\begin{figure}[htbp]
  \centering
  \includegraphics[width=1.0\textwidth]{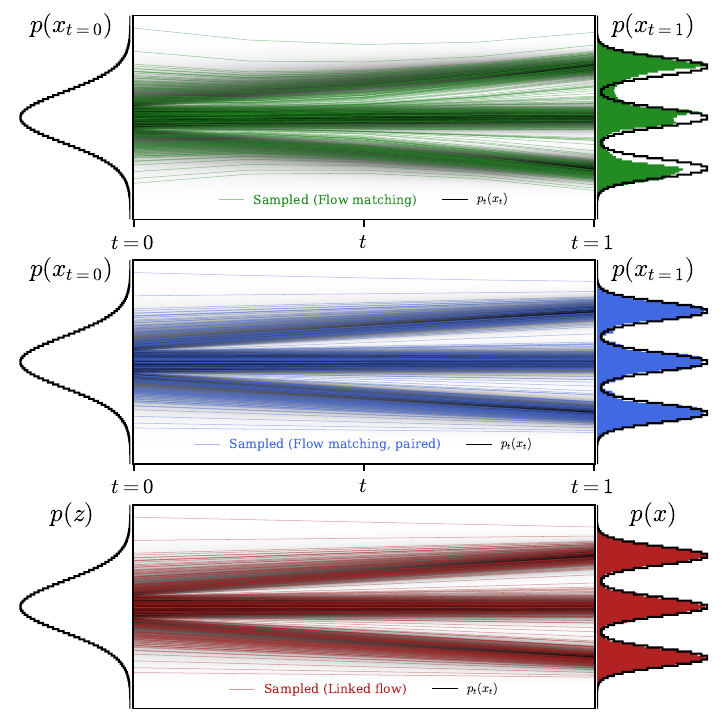} 
  \caption{A comparison of the sampling paths induced by the mapping $u_\phi$ for linked flows (red) to those induced via the flow velocity fields $v_\phi$ learned from flow matching, with ordered pairings $(z, x)$ (blue) and without (green), alongside the marginal interpolating paths from flow matching (black). Our method explicitly constructs straight paths that are traversed in a single step (with no time parametrization) whereas flow matching paths (induced by the learned marginal velocity field) are by default implicitly curved (unless paired). The comparison used the same dataset, architecture and training hyperparameters. 
  The black histogram on the left/right shows the training latent/data distribution, while the colored histograms show the sampled distribution of the respective method. See also \cref{fig:x_to_y_1d} for a more complex example with a non-trivial latent distribution.}
  \label{fig:introduction_figure} 
\end{figure}

\subsection{From flow matching to linked flows}\label{ssec:linked_flow}

Whilst training a flow model, no implicit pairing (ordering) of the samples from the base and data distributions is assumed, yet a flow model must define the paths $\psi_t$ in a bijective manner. Once a flow matching model is trained, this results in a velocity field that implicitly pairs the samples\footnote{Indeed, this is what \cite{liu2022rectifiedflow} and \cite{rectifieddiffusion} implicitly use to generate their ordering, which is required for the straight \enquote{rectified} paths.} (as shown in the top panel of Figure \ref{fig:introduction_figure}). Therefore, the construction of a flow matching model implicitly performs two tasks at the same time: it constructs flow paths $\psi_t$ that link samples from the latent space $Z$ to samples from the data space $X$ in an ordered fashion, and it makes sure those flow paths $\psi_t$ are curved such that the transformation $\hat{x}(z) = \psi_{t=1}$ properly transforms the probability densities. In this problem we identify two sub-problems 1) the matching of samples in latent and data space and 2) the generation of correct flow paths.

If we solve the first sub-problem through other means (see \cref{ssec:ordering}), the second task can potentially be much simpler. So simple, in fact, that the use of an ODE becomes superfluous. While it has been recognized in \cite{tong2024improvinggeneralizingflowbasedgenerative} and \cite{pooladian2023multisampleflowmatchingstraightening} that such ordered solutions straighten paths, the solution of an ODE-based flow is still employed. Contrarily, \cite{liu2022rectifiedflow} and \cite{rectifieddiffusion} abandon the ODE but replace their actual data samples with the projections of the latent sample through a trained flow. Neither is satisfactory, but utilizing their respective strengths yields a fast and accurate algorithm, described in \cref{ssec:complete} below.

In a one-dimensional example, shown in \cref{fig:introduction_figure}, the effect of the pre-ordering of samples on the flow matching algorithm is shown (see \cref{ssec:exps:1d} for more details on the setup). Naturally, the curvature of all paths is removed in this case (i.e. one has $\psi_t = x_t$ connecting the samples as an optimal solution). This is because the flow matching objective is to minimize
\begin{equation}
   L^\mathrm{FM}(\phi) = \mathbb{E}_{t, x, x_t}\bigg [ \big \|v_\phi(x_t, t)-v_t^*(x_t,t) \big \| \bigg ],
\end{equation}
along paths $x_t = z + t (x-z)$ with $v^*(x_t,t) = x-z$. Let us make the dependence on the samples more explicit by writing the loss as
\begin{equation}
   L^\mathrm{FM}(\phi) \approx \frac{1}{N} \sum_{i=1}^N\mathbb{E}_{t}\bigg [ \big \|v_\phi(z_i + t(x_i-z_i), t)-(x_i-z_i) \big \| \bigg ],
\end{equation}
In the case that the samples are ordered ($\sox_i,\soz_i$), there is nothing preventing the network from learning $v_\phi(\soz_i + t(\sox_i-\soz_i), t) \approx \sox_i-\soz_i$, because this introduces a unique solution everywhere. In the un-ordered flow matching this could in principle happen if $z_i + t (x_i - z_i) = z_j + t (x_j-z_j)$, i.e. if
\begin{equation}
    t = \frac{z_j-z_i}{(x_i-z_i) - (x_j-z_j)} = \frac{1}{1-h}\in [0,1],
\end{equation}
with $h = (x_j-x_i)/(z_j-z_i)$. It is obvious that such a problematic intersection exists if $h< 0$, which is equivalent to two samples being \enquote{swapped}.\footnote{Conversely, the sorted samples $(\sox_i,\soz_i)$ obviously have the property that no intersection exists since $\bar{h} = (\bar{x}_j - \bar{x}_i)/(\bar{z}_j-\bar{z}_i) > 0$. This is because $\bar{x}_j>\bar{x}_i$ only iff $j>i$ which implies $\bar{z}_j>\bar{z}_i$ and $\bar{x}_j<\bar{x}_i$ only iff $j<i$ which implies $\bar{z}_j<\bar{z}_i$. The case $h=0$ or $\bar{h}=0$ is prevented by disallowing duplicate samples $z_i\neq z_j$.} Since the sorting of $\mathcal{X}$ and $\mathcal{Z}$ ensures that the optimal solution is not prevented, the network is free to learn the optimal solution; straight lines. Note that the corresponding transformation $T$ is technically only optimal on the sample $\mathcal{X}$ and $\mathcal{Z}$, as even the straight path transformation needs to be interpolated for arbitrary $z$, and this interpolation needn't follow the true optimal solution, given by $x^*(z) = F_x^{-1}(F_z(z))$. 

Geometrically speaking, curvature in the sampling paths formed by neural networks in flow matching is only a consequence of the dynamics of FM having to avoid crossing lines for a unique solution to the reverse ODE. Theoretically, once a pairing is obtained, an interpolation with a time variable is not necessary since the velocity can remain constant -- this is evident in the middle panel of \cref{fig:introduction_figure}. Therefore, once the ordering problem is solved, one only needs to predict a single time-independent velocity $v(z)$ that has the property $v(\soz_i)=\sox_i-\soz_i$. However, in this case we might as well directly predict $u_\phi(z)$ with the property that $u_\phi(\soz{}_i) \approx \sox_i$.\footnote{This also avoids problems when two samples $x_i$ and $x_j$ are nearby while $z_i$ and $z_j$ are far apart. Let's say $x_j = x_i+\epsilon$. In such a case $z_j + v(z_j) = x_j = x_i+\epsilon = z_i + v(z_i) + \epsilon$. Then one needs a function $v(z)$ with $v(z_j)-v(z_i) = z_j-z_i + \epsilon$, i.e. the $v(z)$ has to predict a tiny deviation from the identity map, which can be numerically unstable if $\epsilon \ll z_j - z_i$\,.} Note that this also has the advantages outlined in \cite{backtobasics}. This motivates a loss function
\begin{equation} \label{eq:loss}
    L(\phi) = \mathbb{E}_{(x, z)}\bigg [ \big \|u_\phi(z) - x\big \| \bigg ]
\end{equation}
where the expectation iterates over \emph{pairs} of $(x_i,z_i) \in (\mathcal{X},\mathcal{Z})$. Note that this loss can be applied to both the paired and the unpaired case in general, and we show comparisons of performance between these in \cref{sec:experiments}. The generative model will then adopt the parameters $\phi^\mathrm{best} = \argmin_\phi L(\phi)$ and the transformation is simply
\begin{equation}
    \hat{x}(z) = u_{\phi^\mathrm{best}}(z)
\end{equation}
which for any new sampled $z'$ gives a corresponding $x' = u_{\phi^\mathrm{best}}(z')$, which are at least approximately distributed according to $p(x)$ if $\mathcal{X}$ is a representative sample. Note that by the universal approximation theorem \citep{HORNIK1989359}, it is always possible to find some $u_\phi(x)$ in principle even for unsorted samples, but the network architecture can be kept much simpler if we allow for sample resorting.

\subsection{High-dimensional ordering}\label{ssec:ordering}

It is well known that in higher dimensions, no simple CDF-matching can be found (see however the Rosenblatt transform, \citealt{Rosenblatt1952}). In general, the operation of finding an indexing of two sets $(\mathcal{X},\mathcal{Z})$ is called the assignment problem, which is a sub-problem of the optimal transport task. The optimal transport and assignment problems are widely encountered problems in a wide range of fields and especially in industrial settings. Hence the solutions to such indexing problems are widely known, as long as the cost matrix can be defined for the given problem. The cost matrix is simply the matrix with elements $c_{ij}$ that assign a cost to the pairing of the sample $x_i$ to $z_j$\,. Note that in general, the construction of a transport plan (the optimal pairings of $x_i$ and $z_j$) could be subject to the NP-hard problem of the weighted quadratic assignment problem whereas a given assignment $x_i \to z_j$ changes the cost of a different assignment $x_k \to z_m$ with ($k\neq i$ or $j \neq m$). In our case the cost function will be constructed to be local and therefore the simpler assignment problem (with very well known solutions) will be our ordering problem. Note that once a pairing $x_i$ to $z_j$ has been found, we can simply construct a permutation $P(i)=j$ for all pairs and sort $\mathcal{Z}$ according to the that permutation (generating $\mathcal{\bar{Z}}_i = z_{P(i)} = \mathcal{Z}_{P(i)}$).

The task of the network to predict $u_\phi(z_i)\approx x_i$ only requires that the function $T^*(z_i) = x_i$ be sufficiently straightforward to approximate by the chosen forward model $u_\phi$. Therefore, a first guess for the loss would involve the average Jacobian $\partial z/\partial x$ evaluated for all possible pairings. However, due to the non-local nature of evaluating the discretised Jacobian for a given sample set $\mathcal{X}$ (leading to a weighted quadratic assignment problem), this solution is not optimal. Instead, a much simpler solution is to sort the (normalized) samples in such a way that their transformation $T^*(z_i) = x_i$ is as close as possible to the identity map $T^*(z) \approx z$. While this is of course not generally possible, we have found that numerically such a condition is sufficient for convergence. Therefore, our assignment problem simply consists of a cost matrix
\begin{equation}\label{eq:cost}
    c_{ij} = \| z_i - x_j\|
\end{equation}
because then the assignment of $z_i$ which is transformed to $T^*(z_i)=x_i$ is as close as possible to the assigned sample $x_j$ (and in the ordered case for the optimal transformation $c$ would be diagonal). Solutions to the linear assignment problem are well known, and are commonly solved by the Hungarian algorithm for non-excessive sample sizes. We discuss solutions for \mbox{$\log_{10}(N) \gg 4$} in \cref{ssec:lim:largeN}, though for the tests shown here we employ the Hungarian algorithm solution since we consider $N \lesssim 10^4$ (see \cref{sec:experiments}). Note that for e.g. MNIST this matching procedure takes fewer than 10 minutes on a standard laptop and is thus typically not a prohibitive pre-processing step in the pipeline.

Importantly, unlike \cite{liu2022rectifiedflow} and \citep{rectifieddiffusion}, we do not replace the data $\mathcal{X}$ with some flow predictions $\mathcal{\hat{X}}$ but simply re-index the latent samples $\mathcal{Z}$.

\subsubsection{Note on high dimensionality}\label{ssec:highd}
An interesting aspect of this ordering is that while it is very relevant in low dimensionalities, it actually can become superfluous if the data are sparsely distributed in a high-dimensional space, e.g. for common ML benchmarking datasets such as MNIST and Oxford Flowers. Already in dimension $D \geq 2$ the probability of two random (unordered) matchings $(x_i, z_i)$ and $(x_j, z_j)$ generating a path intersecting at some $t \in [0,1]$ has probability measure 0. However, it is not just the collision of lines that prevents good performance in such cases, but rather the deviation of $T^*(z)$ from a simple function. Therefore, in two dimensions the transformations corresponding to non-sorted matchings are still hard to approximate for most forward models. However, as the dimensionality increases, this problem is ameliorated, a \enquote{blessing} of dimensionality. Generally, as sample dimension increases mildly we see in \cref{ssec:scaling,ssec:mnist} that even unpaired linked flows can give somewhat satisfactory performance, especially in near-Gaussian cases. We attribute this to the sparsity of the data in a high-dimensional space, leading to a lower intrinsic dimension of the data compared to its embedding space and hence the possibility to approximate $\hat{x}(z)$ through a tangent linear plane on the lower-dimensional intrinsic data manifold \citep{Donoho2000HighDimensionalDA}. Indeed, this blessing of high dimensionality was mentioned already in \citep{liu2022rectifiedflow} for rectified flows and a one-step ODE was advertised in high dimensions since the flow paths straighten out in this case. In some sense we generalize this result and completely remove the need for any ODE, even during training and in lower dimensions (which can be useful for e.g. SBI applications \citealt{SBI, pmlr-v89-papamakarios19a, pmlr-v97-greenberg19a, DELFI}).

However, at very high dimensionality ($D \gg 1000$) the distance metric of \cref{eq:cost} loses its meaning. In such a case, also the \emph{direction} of the transformation map $T$ of the samples $\mathcal{X}$ to the \enquote{sorted} $\mathcal{Z}$ becomes a very rapidly changing function of the position $z$, which prevents efficient learning. This is explicitly a major limitation of the current approach of using \cref{eq:cost} for sorting. We expect that in future work other sorting algorithms in high dimensions will need to be investigated and applied, especially when tackling image generation tasks, which present a very sparsely sampled subspace of data within the manifold. We describe possible approaches in \cref{ssec:lim:highd}. We stress that for most applications in the context of SBI or emulation the dimensionality is not as high $(D < 1000)$ and therefore the algorithm presented here is sufficient and because of its speed in both training and sampling often preferable. Indeed, SBI in higher dimensions can be more generally problematic as we argue at the end of \cref{ssec:lim:cond}.

\begin{algorithm}
    \caption{Linked flow\label{alg:main}}
    \begin{algorithmic}[1]
    \Require Dataset $\mathcal{X}$, parameterized forward model architecture $u_\phi(z)$ (e.g. deep neural network)

    \State Generate new latent samples $\mathcal{Z}$ according to some arbitrarily chosen $p(z)$ (typically multivariate Gaussian).
    \State Compute cost matrix $c_{ij}$ according to \cref{eq:cost}.
    \State Solve the linear assignment problem, obtaining a permutation $P(i)$.
    \State Generate sorted/paired latent sample $\mathcal{\bar{Z}}$.
    \State Train forward model $u_\phi(z)$ with loss \cref{eq:loss}, using pairs of $(\bar{x}_i, \bar{z}_i)$ from $(\mathcal{X},\mathcal{\bar{Z}})$ via gradient descent. 
    \State Stop after iteration count or loss target, obtain $\phi^\mathrm{best}$.

    \Ensure Trained generative model $u_{\phi^\mathrm{best}}(z)$.
    \end{algorithmic}
\end{algorithm}

\subsection{Summary of the complete method}\label{ssec:complete}

We use a forward model $u_\phi(z)$ to approximate the optimal sample transformation \mbox{$T^*: z \to x^*(z)$} that would generate the correct probability distribution. In order for this forward model to converge, we first pair data and latent samples, and then train the forward model. The loss is \cref{eq:loss}, and the training pipeline is summarized in \cref{alg:main}.

\section{Experiments} \label{sec:experiments}

In this section we show the performance of the proposed algorithm in a number of test cases. Many of these test cases are purposefully in low dimensionality ($D\leq 16$) -- this is where the advantage over traditional approaches of the algorithm proposed in this work is most evident, and also where the understanding of the probability densities can still be verified from traditional interpretation tools like triangle plots or histograms. To show that the algorithm also generalizes to reasonably high dimensionality, we perform a dimensionality scaling study up to $D=128$ in \cref{ssec:scaling} and we also show the performance for the MNIST digit recognition task ($D=784$) in \cref{ssec:mnist}.

We note that in principle the performance of any explicit experiment will depend on the precise employed architecture to model $u_\phi(z)$. While we provide a novel framework for the overall task, the choice of architecture can and should be adopted to the problem at hand. Therefore, it should be recognized that any result could be further improved by optimizing the choice of architecture. However, the main point of this work is to show that for the same architecture or computational cost, the \texttt{linked flow} framework outperforms more traditional frameworks like flow matching, at least in the reasonably high dimensions investigated here.

As such, in the comparisons to flow matching algorithm, we chose to compare models of the same architecture, except for the additional conditioning on $t$ in the flow matching context, where we chose to concatenate the $t$ values to the input layer of our fully connected neural network.

The implementation details of the specific comparisons employed within this work are further described in \cref{app:impl}. We did not perform any architecture-specific optimization or hyperparameter tuning for these benchmarks. These results demonstrate that the method achieves good performance `out-of-the-box' without requiring specific adjustments. For example, we use only a single loss term without any restrictions on the architecture, employing whatever architecture is commonly used for the given problem.

\subsection{One-dimensional}\label{ssec:exps:1d}

In a initial set of tests we demonstrate the performance of the \texttt{linked flow} model on one-dimensional data. In these cases the optimal solution is known through CDF matching and it is possible compare the corresponding network predictions to the known optimum, providing a good test bed to build intuition on the performance of the algorithm.

\subsubsection{Initial example details}

\begin{figure}[htbp]
  \centering
  \includegraphics[width=0.95\textwidth]{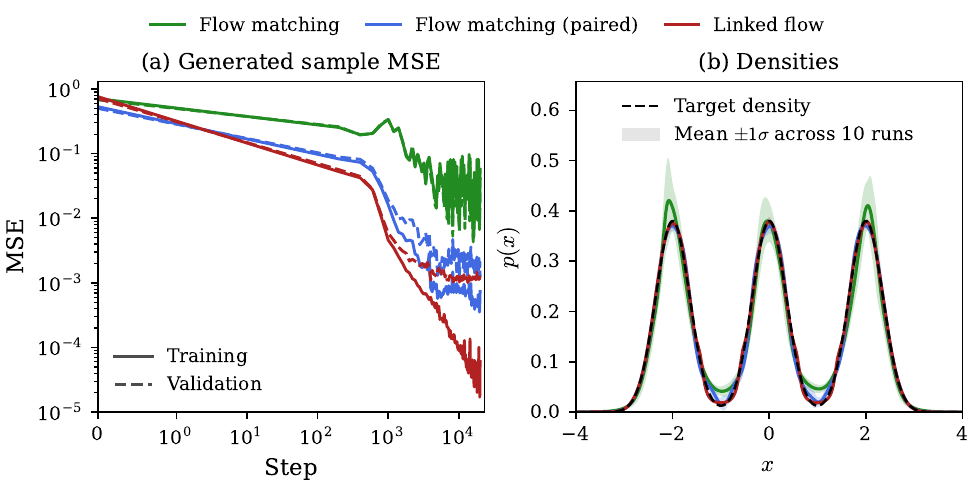} 
  \caption{Left panel: The MSE on training (solid) and validation (dashed) generated samples for \texttt{linked flow} (red) and flow-matching model (green) trained on data drawn from a one-dimensional Gaussian mixture. We also show the flow matching model trained on paired samples in blue. Right panel: Mean and standard deviation of the corresponding density estimations, as well as the target data density (in black dashed).}
  \label{fig:introduction_loss}  
\end{figure}

To obtain the results shown in \cref{fig:introduction_figure} we train a flow-matching model and our linked flow model on samples $z\sim p(z)$ and $x\sim p(x)$ drawn respectively from a unit Gaussian and a Gaussian mixture model with means $(-2, 0, 2)$, standard deviations 0.35, and weights 1/3. The architectures are identical for all models and are initialized with the same weights. The MSE of the generated samples for the separate models are shown in \cref{fig:introduction_loss}. It is evident that the \texttt{linked flow} generates much more accurate samples compared to naive flow matching, leading to the much better performance in recovering the sample distribution already shown in \cref{fig:introduction_figure}.

In \cref{fig:introduction_figure,fig:introduction_loss} we also show the performance of the flow matching algorithm trained on the same \emph{paired} sets of latents that we use for the \texttt{linked flow} case. In this setting, the performance of the flow matching algorithm also improves dramatically, since the dual task of connecting samples via a bijective map and the construction of flow paths that generate the desired probability distribution is reduced to just the latter half. Interestingly, despite this the performance for paired flow matching is still slightly worse than for the direct linked flow -- this small difference in performance might be caused by diverse factors, such as the more complicated loss landscape, the more difficult training procedure, or the finite numerical accuracy of the ODE associated to the flow matching paradigm.

For the dataset in this example, we timed each model 100 times on a single CPU, generating 4\,096 samples per run from pre-generated Gaussian noise and excluding compilation time. The median sampling time was 0.512 ms for linked flow and 3.863 ms for flow matching with five Heun steps\footnote{This is the minimal number to get reasonably accurate results in this specific example, as evaluated by visually comparing generated sample distributions with different number of Heun steps.}, making linked flow approximately 7.5 times faster in this setup.

In the right panel of \cref{fig:introduction_loss} we also show that the \texttt{linked flow} approach introduced here is also useful for density estimation, where it can recover multi-modal probability distributions. We evaluate the accuracy of the predicted probability distribution using the Kullback-Leibler divergence over the entire support of the data for five independent seeds, giving~\mbox{$0.0278 \pm 0.0079$ nats} of divergence for traditional flow matching, which can be  compared to \mbox{$0.00166 \pm 0.00029$ nats} for \texttt{linked flow} (and \mbox{$0.0068 \pm 0.0013$} nats for flow matching on paired samples), showing a factor 17 (factor 4) improvement. Note that we use the exact Jacobian term for the density estimation with the flow matching model that we compare to, and do not rely on the Hutchinson trace estimation \citep{ffjord, song2021score_sde}.

\begin{figure}[p] 
  \centering
  \includegraphics[width=\textwidth]{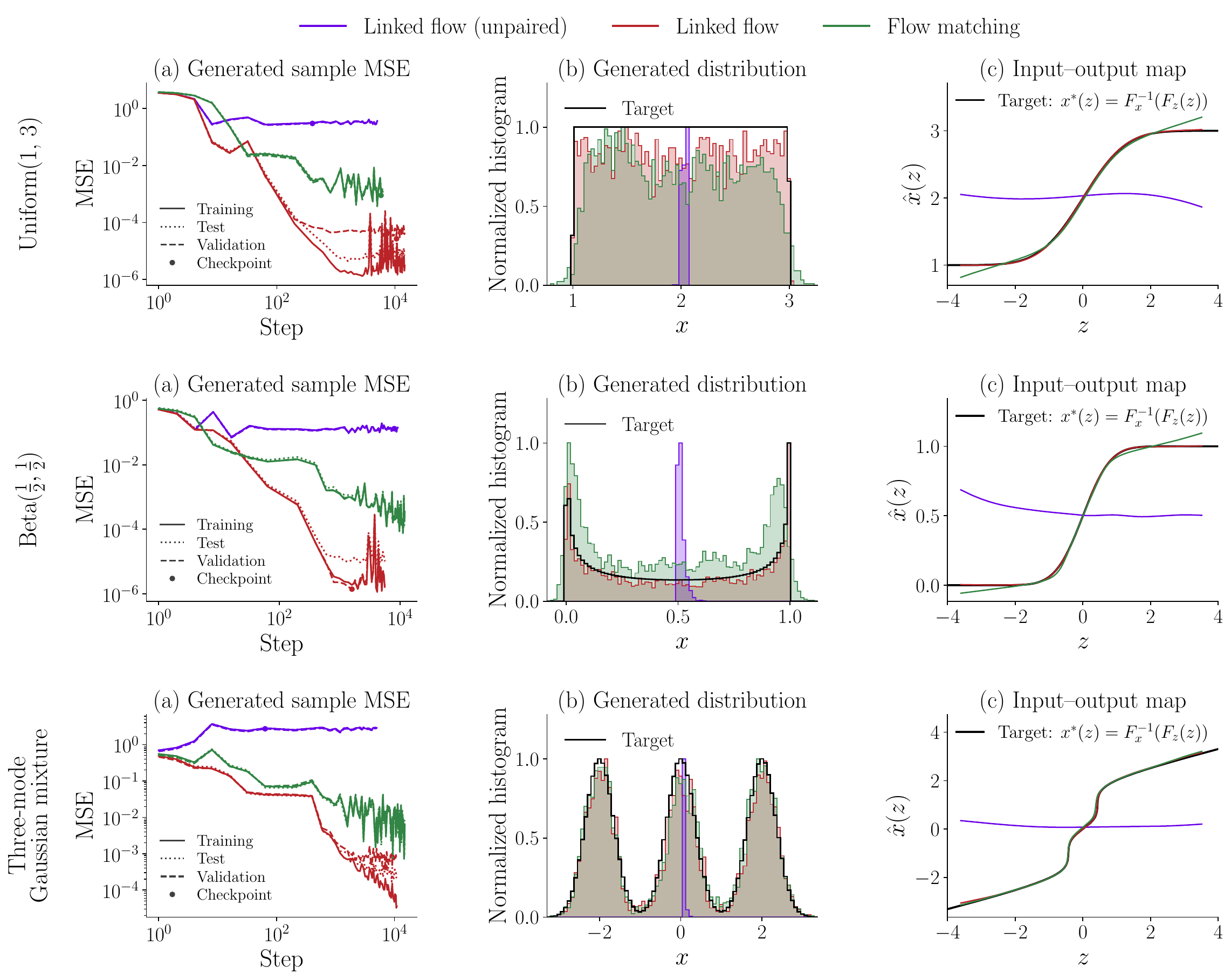}
  \caption{\label{fig:exps:1d}Training outcome for a few 1D distributions, for the \texttt{linked flow} (LF) model with unpaired or paired samples to train with as well as the flow matching (FM) approach. Ordering/pairing is a crucial component of the method in low dimensionality. (Top) Uniform distribution between $1$ and $3$. (Middle) Beta distribution $\alpha=\beta=0.5$, between $2$ and $12$. (Bottom) Sum of three well-separated Gaussians. (Left) MSE on the predicted sample compared to the data samples (for training, test, and validation samples), showing how the paired LF outperforms other methods, and how the unpaired LF is unable to learn anything but the mean. (Middle) Sample distributions after training, showing excellent agreement between the linked flow distribution and the training distribution, outperforming the FM trained with the same architecture. (Right) Transformation learned by the network, compared to the optimal transformation obtained from CDF matching, showing the very close matching of the learned transformation of the LF with the optimal.}
\end{figure}

\subsubsection{Overview of 1D cases}

In \cref{fig:exps:1d} we show a number of further examples in which the linked flow performance is compared to flow matching, showing the increased performance in all investigated cases. The target distributions are a uniform distribution from 1 to 3, $\mathrm{Uniform}(1, 3)$; a Beta distribution with $\alpha=\beta=1$ (defined as usual on $x \in [0,1]$, $\mathrm{Beta}(0.5, 0.5)$; and a Gaussian mixture with means $(-2, 0, 2)$, standard deviations $(0.35, 0.35, 0.35)$, and weights $(1/3, 1/3, 1/3)$.

We perform the Cramér-von Mises and Kolmogorov-Smirnov statistical tests for 4\,096 generated test samples (repeated for 5 independent seeds), and show the results in \cref{tab:one-dimensional-goodness-of-fit}. There, the number of accepted seeds are those where the $p$-value of a given test remains within the $95\%$ confidence interval (unadjusted for having multiple seeds). We find that the linked flow consistently achieves test statistics that are statistically indistinguishable from the samples generated from the true distribution. Only in the singular case of the KS test for the Beta(0.5,0.5) distribution a test can distinguish the linked flow cases from the true distribution. This is in contrast to traditional flow matching based on the same architecture, which can be distinguished in most cases (only passing at most a single out of five seeds). We conclude that in the 1-dimensional case the linked flow achieves near-optimal performance, strongly outperforming traditional methods such as flow matching. In \cref{app:flowmap} we compare linked flows to flow maps \citep{boffi2025buildconsistencymodellearning} on the same Gaussian mixture distribution as mentioned earlier.

\begin{table}[htbp]
\centering
\small
\setlength{\tabcolsep}{2pt}
\begin{tabular}{l  rr r}
\hline
 &  \qquad CvM statistic & \qquad KS statistic& \quad Accepting seeds\\
Method & $10^5 w^2$ & $10^2 D$ & CvM; KS
\\
\hline
\multicolumn{4}{l}{\textbf{Uniform(1, 3)}} \\
LF & $2.98\pm 1.36$ & $1.41\pm 0.16$ & 5/5; 5/5
\\
FM & $14.04\pm 7.18$ & $2.53\pm 0.66$ & 1/5; 1/5
\\ \addlinespace[0.2em]
Paired FM & $2.92\pm 1.25$ & $1.34\pm 0.13$ & 5/5; 5/5
\\
Unpaired LF & $7730\pm 255$ & $48.32\pm 0.84$ & 0/5; 0/5
\\ \addlinespace[0.2em]
Ref.--Ref. & $2.36\pm 1.57$ & $1.17\pm 0.32$ & 5/5; 5/5
\\
\hline
\multicolumn{4}{l}{\textbf{Beta(0.5, 0.5)}} \\
LF & $4.77\pm 1.00$ & $3.26\pm 0.54$ & 5/5; 0/5
\\
FM & $34.62\pm 17.02$ & $4.26\pm 0.87$ & 0/5; 0/5
\\ \addlinespace[0.2em]
Paired FM & $4.71\pm 0.58$ & $2.45\pm 0.29$ & 5/5; 0/5
\\
Unpaired LF & $7868\pm 102$ & $48.57\pm 1.19$ & 0/5; 0/5
\\ \addlinespace[0.2em]
Ref.--Ref. & $3.87\pm 5.62$ & $1.30\pm 0.64$ & 4/5; 4/5
\\
\hline
\multicolumn{4}{l}{\textbf{Gaussian mixture}} \\
LF & $3.12\pm 1.41$ & $1.40\pm 0.17$ & 5/5; 5/5
\\
FM & $16.52\pm 6.39$ & $2.83\pm 0.63$ & 1/5; 1/5
\\ \addlinespace[0.2em]
Paired FM & $2.74\pm 1.44$ & $1.25\pm 0.26$ & 5/5; 5/5
\\
Unpaired LF & $7335\pm 577$ & $47.72\pm 3.48$ & 0/5; 0/5
\\ \addlinespace[0.2em]
Ref.--Ref. & $4.41\pm 1.72$ & $1.59\pm 0.23$ & 5/5; 5/5
\\
\hline
\end{tabular}
\caption{Goodness of fit comparisons to the known target distribution; lower statistics are better. Each evaluation uses $4\,096$ samples with 5 independent realizations/seeds, and an unadjusted acceptance threshold of $p > 5\%$. Targets: $\mathrm{Uniform}(1, 3)$; $\mathrm{Beta}(0.5, 0.5)$ on $[0,1]$; Gaussian mixture with means $(-2, 0, 2)$, standard deviations $(0.35, 0.35, 0.35)$, weights $(1/3, 1/3, 1/3)$. The Kolmogrov-Smirnov (KS) test uses the two-sided normalized statistic $D$ and its exact finite-sample null distribution, while the Cram\'er--von Mises (CvM) test uses the sample-size-normalized CvM statistic $w^2$. In each case, we use the model checkpoint from its minimum validation loss. The mean/standard deviation of the statistics are derived over the 5 seeds. LF denotes \texttt{linked flow} and FM denotes flow matching. We also show paired FM results and unpaired LF results for reference, highlighting that the default comparison should be between LF and FM. The Ref.--Ref. comparison uses independent draws from the target, providing a finite-sample reference.
}
\label{tab:one-dimensional-goodness-of-fit}
\end{table}

\subsubsection{Mapping between non-Gaussian distributions}

\begin{figure}[htbp]
  \centering
  \includegraphics[width=0.95\textwidth]{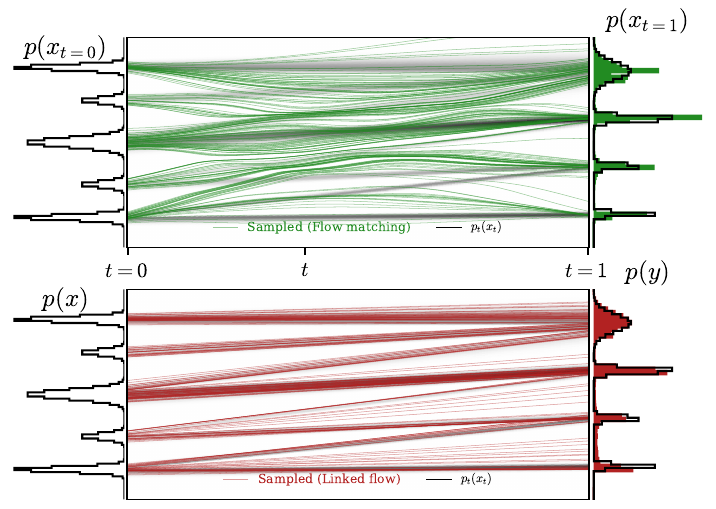} 
  \caption{Comparing two mappings between separate non-Gaussian distributions using \texttt{linked flows} (red) and flow matching (green), using the same layout as \cref{fig:introduction_figure}. Sampling the flow matching used 128 Heun steps. Both the flow matching and linked flow models use the same training and architecture hyperparameters, see \cref{app:impl}.}
  \label{fig:x_to_y_1d}  
\end{figure}

Both traditional flow matching and the \texttt{linked flow} approach presented here are able to establish mappings between an arbitrary latent and data distribution. To show that the newly presented approach retains that ability and to highlight the sources of error in the traditional flow matching algorithm, we show such a complex highly non-Gaussian and multi-modal example in \cref{fig:x_to_y_1d}.

This figure shows where sources of error in flow matching are introduced; paths that are at the top of the lowest latent mode are targeted upwards, towards one of the top data modes, intercepting the sampling path that would be optimal for the second-lowest latent mode (shown in grey in the background), where the velocity is sharply bent to follow that path (according to the flow matching loss directive), with some sampling paths finally bending down again at flow times $t \to 1$ to reach back down to the lowest data mode. Similarly, curved paths with multiple bends are apparent throughout the top panel, while the bottom panel by definition includes only straight paths. 

For \texttt{linked flow} the time for generating 4096 samples averaged over 5 random seeds gives $t_{\mathrm{LF}} = (0.525 \pm 0.059)\,\mathrm{ms}$, while for flow matching the timing depends on the number of Heun steps taken. We have visually confirmed that at least 8 Heun steps are required to map all the modes of the target distribution, leading to a timing of $t_{\mathrm{FM},\,8} = (5.179 \pm 0.295)\,\mathrm{ms}$ (speedup factor $\sim 10$), with strongly diminishing returns in accuracy above 16 Heun steps, corresponding to a timing of $t_{\mathrm{FM},\,16} = (10.089 \pm 0.360)\,\mathrm{ms}$ (speedup factor $\sim 20$). For reference, the paths in the top panel of \cref{fig:x_to_y_1d} used 128 steps (factor $\sim 150$).

\begin{table}[htbp]
\centering
\footnotesize
\setlength{\tabcolsep}{3pt}
\begin{tabular}{lrrrr}
\toprule
Method & \qquad Energy statistic & \quad Sliced Wasserstein  & \multicolumn{2}{c}{Accepted seeds} \\
\cmidrule(lr){4-5}
& $10^4 U$ & $10^2\mathrm{SW}_2$ & Energy & $\mathrm{SW}_2$ \\
\midrule
\multicolumn{5}{l}{\textbf{Checkerboard}} \\
LF & $1.57\pm 8.06$ & $5.02\pm 1.31$ & 5/5 & 5/5 \\
FM & $30.58\pm 36.46$ & $7.35\pm 2.76$ & 3/5 & 3/5 \\
Ref.--Ref. & $0.22\pm 6.36$ & $4.70\pm 0.88$ & 5/5 & 5/5 \\
\addlinespace[2pt]
\multicolumn{5}{l}{\textbf{Two circles}} \\
LF & $2.87\pm 20.05$ & $4.55\pm 1.94$ & 4/5 & 4/5 \\
FM & $18.07\pm 10.36$ & $6.59\pm 1.15$ & 3/5 & 3/5 \\
Ref.--Ref. & $2.03\pm 8.66$ & $4.68\pm 1.09$ & 5/5 & 5/5 \\
\addlinespace[2pt]
\multicolumn{5}{l}{\textbf{Eight Gaussians}} \\
LF & $1.95\pm 9.37$ & $5.59\pm 1.58$ & 5/5 & 5/5 \\
FM & $9.30\pm 15.98$ & $5.90\pm 2.19$ & 4/5 & 4/5 \\
Ref.--Ref. & $4.12\pm 16.42$ & $5.66\pm 2.11$ & 4/5 & 4/5 \\
\addlinespace[2pt]
\multicolumn{5}{l}{\textbf{Two moons}} \\
LF & $-6.69\pm 6.40$ & $3.54\pm 0.88$ & 5/5 & 5/5 \\
FM & $9.08\pm 16.12$ & $5.39\pm 1.58$ & 4/5 & 4/5 \\
Ref.--Ref. & $-0.45\pm 12.29$ & $4.24\pm 1.58$ & 5/5 & 5/5 \\
\addlinespace[2pt]
\multicolumn{5}{l}{\textbf{Pinwheel}} \\
LF & $-0.81\pm 11.99$ & $4.84\pm 1.43$ & 5/5 & 5/5 \\
FM & $20.63\pm 28.20$ & $6.94\pm 2.55$ & 3/5 & 3/5 \\
Ref.--Ref. & $-2.73\pm 2.95$ & $5.00\pm 0.39$ & 5/5 & 5/5 \\
\addlinespace[2pt]
\multicolumn{5}{l}{\textbf{Four rings}} \\
LF & $1.74\pm 6.12$ & $5.01\pm 0.43$ & 5/5 & 5/5 \\
FM & $9.81\pm 9.42$ & $5.87\pm 0.91$ & 4/5 & 4/5 \\
Ref.--Ref. & $-0.08\pm 9.96$ & $4.66\pm 1.45$ & 5/5 & 5/5 \\
\addlinespace[2pt]
\multicolumn{5}{l}{\textbf{S curve}} \\
LF & $-2.98\pm 12.15$ & $4.01\pm 1.49$ & 5/5 & 5/5 \\
FM & $22.79\pm 23.43$ & $6.90\pm 2.29$ & 2/5 & 3/5 \\
Ref.--Ref. & $-6.81\pm 3.75$ & $3.71\pm 0.63$ & 5/5 & 5/5 \\
\addlinespace[2pt]
\multicolumn{5}{l}{\textbf{Swiss roll}} \\
LF & $-1.42\pm 10.37$ & $4.64\pm 1.41$ & 5/5 & 5/5 \\
FM & $34.26\pm 23.91$ & $8.65\pm 1.63$ & 2/5 & 1/5 \\
Ref.--Ref. & $3.09\pm 4.97$ & $5.39\pm 0.65$ & 5/5 & 5/5 \\
\addlinespace[2pt]
\multicolumn{5}{l}{\textbf{Two circles}} \\
LF & $3.72\pm 9.35$ & $5.06\pm 1.09$ & 5/5 & 5/5 \\
FM & $20.22\pm 15.94$ & $6.73\pm 1.53$ & 2/5 & 2/5 \\
Ref.--Ref. & $1.55\pm 14.00$ & $4.67\pm 1.51$ & 4/5 & 4/5 \\
\addlinespace[2pt]
\multicolumn{5}{l}{\textbf{Two spirals}} \\
LF & $0.41\pm 9.38$ & $4.63\pm 0.96$ & 5/5 & 5/5 \\
FM & $15.32\pm 16.71$ & $6.37\pm 1.31$ & 4/5 & 4/5 \\
Ref.--Ref. & $-4.95\pm 5.66$ & $3.95\pm 0.93$ & 5/5 & 5/5 \\
\bottomrule
\end{tabular}
\caption{Two-dimensional tests of Goodness of fit, using the Energy statistic and Sliced Wasserstein distance of \cref{ssec:twodim}. LF denotes \texttt{linked flow}, FM denotes flow matching, and Ref.--Ref. compares another realization of the samples drawn from the reference distribution. We use $B=2\,000$ label permutations and $N=2\,048$ samples for evaluating the test statistics, repeating over 5 independent realizations/seeds, over which we also compute mean and standard deviation. For the sliced Wasserstein $\mathrm{SW}_2$ we use $L=128$. The acceptance of the seeds is computed using an unadjusted threshold $p\geq5\%$. We use 64 Heun steps (128 function evaluations) for FM.}
\label{tab:two-dimensional-energy-test}
\end{table}

\subsection{Two-dimensional}\label{ssec:twodim}

In more than one dimension there is no clear optimal transformation to which the network solution can be compared. However, especially in two dimensions there is still a wide range of interesting test cases for which the performance of the algorithm can be shown, and for which statistical tests between the data and the obtained distribution can be found.

\begin{figure}[p] 
  \centering
\includegraphics[width=\textwidth]{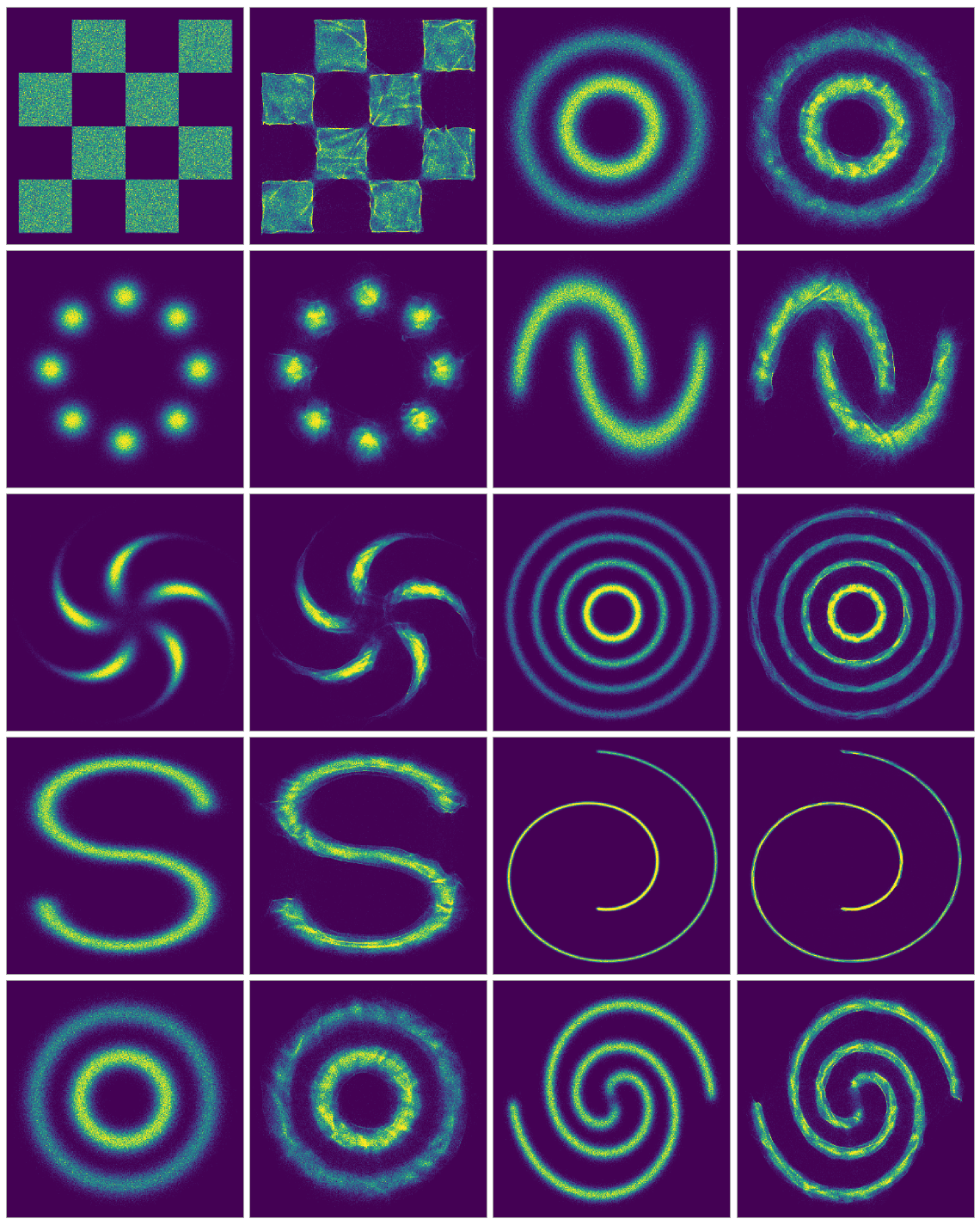} 
  \caption{\label{fig:exps:2d}Sample comparison between the original data samples (left) and the generated samples from \texttt{linked flow} (right) applied to various two-dimensional datasets. The same MLP architecture and training hyperparameters were used for each experiment (200 neurons per layer, 4 layers). No smoothing has been applied.}
\end{figure}

The \texttt{linked flow} model is able to recover near arbitrary distributions at high fidelity, as we show in \cref{fig:exps:2d} and quantitatively investigate in \cref{tab:two-dimensional-energy-test}. For the latter, we use two primary statistics well suited for comparing two sets of samples drawn from non-trivial density functions. These are
\begin{enumerate}
    \item The energy statistic $E_U$, which is defined as 
    \begin{equation}
        E_U=\frac{2}{NM}\sum_{i,j}\|X_i-Y_j\|^2-\frac{1}{N(N-1)}\sum_{i\ne j}\|X_i-X_j\|^2-\frac{1}{M(M-1)}\sum_{i\ne j}\|Y_i-Y_j\|^2
    \end{equation}
    with $M$ and $N$ being the number of samples over which the test is being performed. In our cases we always compare for equal sample numbers, i.e. $M=N$.
    \item The sliced Wasserstein distance $S W_2$ is the average of the Wasserstein distance between the one-dimensional projections of the samples over a large number of random unit vectors $e_\ell$ (in our case $L=128$ ones). The one-dimensional Wasserstein distance is computed as usual as the MSE between the sorted samples (hence representing $W_2$). The metric is then
    \begin{equation}
        E_\mathrm{SW_2} = \frac{1}{L} \sum_\ell \left[ \frac{1}{N} \sum_i \left((x \cdot e_\ell)|_\mathrm{sorted,i} - (y \cdot e_\ell)|_\mathrm{sorted,i}
\right)^2\right]    
    \end{equation} 
    where the index \enquote{$\mathrm{sorted,i}$} is the $i$-th sample from the sorted list of samples.
\end{enumerate}

To convert any distance metric into a probability, we use $B=2000$ label permutations and compute $p=(1+\#\{b:S_b\geq S_{\mathrm{obs}}\})/(B+1)$ where $S=E_U$ or $S=E_\mathrm{SW_2}$ is the chosen statistic. Whether a given realization of the random processes such as sample sub-selection and label permutations (seed) is rejected is simply tested by $p\geq\alpha$, with $\alpha=5\%$ not adjusted for having multiple seeds. The case \enquote{reference vs. reference} compares two independently generated target samples.

Note that an unbiased statistic (such as the energy statistic $E_U$) necessarily must allow for negative values for very close matches if its expected value over the true distribution is zero. Hence negative mean values or standard deviations covering negative values in \cref{tab:one-dimensional-goodness-of-fit} are entirely expected. One could use a biased statistic such as the $V$-energy statistic that normalizes by $1/N^2$ and $1/M^2$ instead of $1/N(N-1)$ and $1/M(M-1)$ to enforce positive definite outcomes, but we prefer unbiased estimators.

We find that the linked flow samples are largely statistically consistent with the underlying distribution, with at most one out of five tests being rejected at an $\alpha=5\%$ significance level, which can also occur even for two independent realizations of the reference sample (due to the statistical nature of an unadjusted $\alpha=5\%$ significance level, which is expected to fail on average in 1 out of 20 cases). We also see that it strongly outperforms flow matching in many of the cases, e.g., for the Swiss roll distribution or the two circle distribution.

Therefore, we conclude that flow matching can also recover difficult target distributions in more than one dimension, where an optimal map $T^*$ is unknown. The performance in 2 dimensions is statistically undistinguishable from sampling from the true underlying distribution for the investigated examples.

\subsection{Scaling with dimensionality}\label{ssec:scaling}

To check how well the algorithm holds up to intermediately high dimensionality, we perform a scaling test up to $D=128$. We perform two tests of accuracy, one with a multivariate Gaussian target distribution (for which the exact transport map is known), and one with a mixture of multiple multivariate Gaussian modes. When the target distribution is non-Gaussian, we evaluate the same metrics as in \cref{ssec:twodim} (energy statistic and sliced Wasserstein distance), while for the Gaussian case we additionally show three metrics related to traditional inference summaries, described further below. 

At fixed training set size (meaning samples become sparser in higher dimension), we draw data from a mixture multivariate Gaussian distributions (with either one component for the Gaussian sample, or multiple components for the non-Gaussian sample). The $k$-th component is then distributed according to
\begin{align}
X\mid k  &\sim\mathcal{N}(\mu_k,\Sigma_k),\\
(\mu_k)_j &= a_k+b_k(-1)^{j-1},\\
(\Sigma_k)_{ij} &= \sigma_k^2\rho_k^{|i-j|},
\end{align}
where $a_k$ and $b_k$ jointly determine the position in even/odd dimensions, $\sigma_k$ determines the width and $\rho_k$ the correlation. The probability of selecting the $k$-th component is given by a weight $w_k$ (with evidently $\sum_k w_k =1$). Here the indices $i$, $j$ run over sample dimension whereas $k$ runs over the component index of the Gaussian mixture.

In the case of the single multivariate Gaussian test, we have $w_1=1$, $a_1=0.5$, $b_1=0$, $\sigma_1=1$, and $\rho_1=0.9$. In the multi-component case we have $w_k = (0.1, 0.15, 0.2, 0.25, 0.3)$, $a_k = (-0.25, -1.0, 0.5, 1.5, 3.0)$, $b_k=(-0.5, 1.5, -1.5, 0.75, -0.25$, $\sigma_k = (0.35, 0.55, 0.65, 0.45, 0.60)$, and $\rho_k=(-0.4, 0.15, 0.45, -0.25, 0.65)$. For each model and dimension value in the scaling tests, we generate $100\,000$ evaluation samples, using all of them together with $100\,000$ independent target samples for sliced Wasserstein distances, subsets of $2\,048$ samples from each pool for Energy tests, and $2\,048$ generated samples for KSD.

\begin{figure}[!h] 
  \centering
  \includegraphics[width=\textwidth]{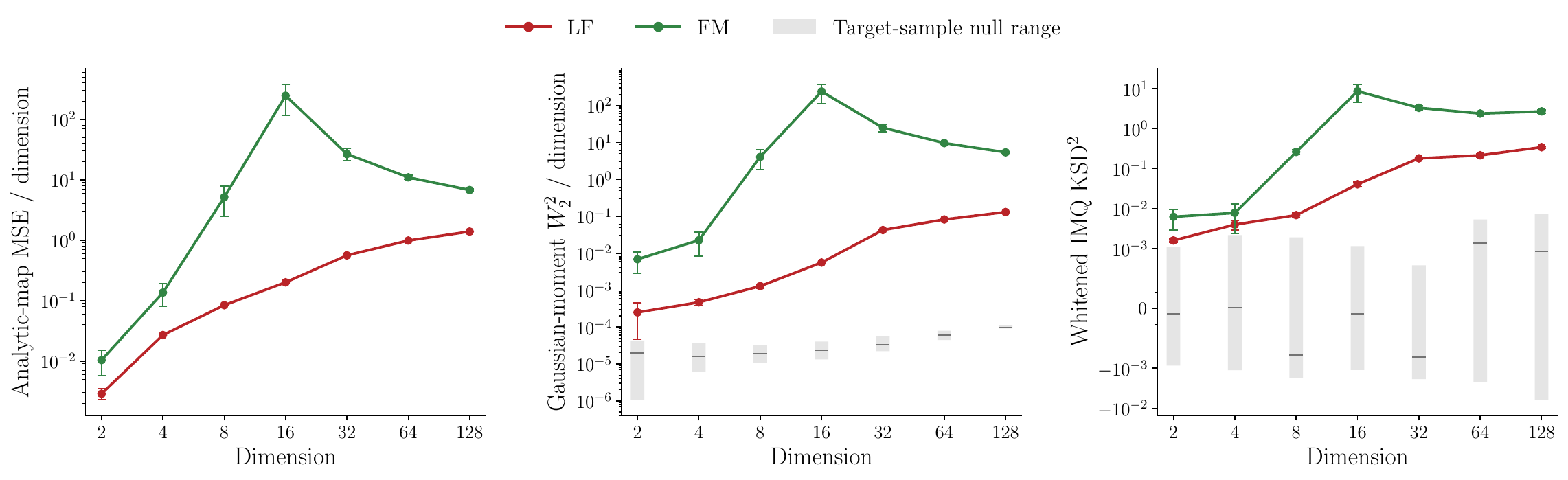} 
    \caption{\label{fig:exps:scaling}
    Accuracy of \texttt{linked flows} (red) and flow matching (green) as the dimension of the data increases. We plot the same statistics described in \cref{ssec:scaling}. We show the mean and standard deviation over 5 seeds. For comparison, we also show the statistics for newly generated reference samples in grey.
    }
\end{figure}

In \cref{fig:exps:scaling}, we show the performance of the three metrics listed below as a function of the dimension, with error bars computed over four random seeds. The \texttt{linked flow} generated mapping consistently outperforms traditional flow matching by at least half an order of magnitude and up to five orders of magnitude in some cases. 

In the Gaussian case, the mapping is performed from a zero-mean unit-covariance multivariate Gaussian in $z$ to a multivariate Gaussian with covariance $\Sigma$ and mean $\mu$ in $x$. The corresponding test statistics we use are
\begin{enumerate}
    \item \textbf{Analytic-map MSE}: The mean squared error between the actual mapping position of a latent sample position and the position derived from an analytical map. \\
    We compute it as\footnote{We define the symmetric positive-definite square root of the covariance $\Sigma$ by using the spectral eigen-decomposition $\Sigma = V \Lambda V^T$ with $V V^T = 1$ being the orthonormal eigenvector matrix and $\Lambda$ being the positive definite diagonal eigenvalue matrix. Therefore, we can construct $\Sigma^{1/2} = V \Lambda^{1/2} V^T$ with $\Lambda^{1/2}$ being the positive definite diagonal matrix containing the square roots of the eigenvectors.}
    \begin{equation}
        E_{\mathrm{MSE}}
        = \frac{1}{N D}\sum_{i=1}^{N}
        \left\|\hat x(z_i)-\left(\mu+\Sigma^{1/2}z_i\right)\right\|^2.
    \end{equation}
    While this metric nicely tests if the optimal solution is found, it is less sensitive to the overall distributional accuracy.\footnote{For example, a transformation that involves a redundant rotation of the latent space would add transformational complexity while keeping the overall distribution the same. This is because $z' = Q z$ with $Q$ with being a rotation matrix ($Q^T Q=1$) has the same distribution as $z$, and correspondingly the transformed samples $x'=\hat{x}(z')$ would have the same distribution as $x=\hat{x}(z)$. However, this would be punished in the simple MSE error metric. One example is the map based on the Cholesky factor (often found in MCMC sampling), namely $x = \mu + L z$ instead of $x = \mu + \Sigma^{1/2} z$, where $L$ with $L^T L = C$ is the Cholesky factor of the covariance matrix. We have $L = Q \Sigma^{1/2}$ with $Q^T Q = 1$.} 
    \item \textbf{Gaussian moment Wasserstein distance}: A distance that combines deviations in the mean and in the covariance matrix of the final distribution. Unlike the Kullback-Leibler divergence, this metric is symmetric and follows the triangle inequality, and does not require estimates of the inverse covariance. It is computed as \citep{OLKIN1982257}
    \begin{equation}
        E_\mathrm{GM-W_2} = \frac{1}{D}\left[
        \|\hat{\mu}-\mu\|^2
        + \operatorname{tr}\!\left(
        \hat{\Sigma}+\Sigma
        -2\left(\Sigma^{1/2}\hat{\Sigma}\Sigma^{1/2}\right)^{1/2}
        \right)\right].
    \end{equation}
    where $\Sigma^{1/2}$ is defined as above, and $\hat{\mu}$ and $\hat{\Sigma}$ are the estimates of the mean and covariance from the generated samples. While this metric nicely tests if the inferred Gaussian parameters of the sampled distribution match those of the target distribution, it is insensitive to non-Gaussianity of the sampled distribution.
    \item \textbf{Kernel stein discrepancy (KSD)}: The KSD measures the deviation of a sample from an known probability distribution by converting the known distribution's gradient into a 'force' acting upon a selection of test points and comparing that to the 'force' generated by the test points themselves. In particular, if the test points follow the known distribution, their 'force' aligns and the result vanishes. This idea is generalized to arbitary vector field of smooth test-functions $f(x) : \mathbb{R}^D \to \mathbb{R}^D$ for sample dimension $D$, of which the Langevin-Stein operator \citep{stein1972bound,chwialkowski2016kernel} compares the 'forces':
    \begin{equation}
        \mathcal{T}_p f(x) = f(x) \cdot \nabla_x \log p(x) + \nabla_x \cdot f(x)~.
    \end{equation}
    When the samples are properly distributed, one has $E[\mathcal{T}_p f(x) ] = 0$, and otherwise the supremum over all normalized test vector fields can be used as a measure of sample divergence. Typically one selects test vector fields taken from a reproducing kernel hilbert space (i.e., similar to sampling from a Gaussian process with a given Kernel, but smoother), which after some algebra yields
    \begin{equation}
        E_\mathrm{KSD} = \frac{1}{N(N-1)}
        \sum_{i\ne j} h_p(w_i,w_j)~,
    \end{equation}
    with whitened samples $w_i = \sigma^{-1/2} ( \hat{x}(z_i)- \mu)$ and with the Stein kernel
    \begin{equation}
        h_p(w, w') = \left[w \cdot w' - w \cdot \nabla_{w'} - w' \cdot \nabla_{w} + \nabla_w \cdot \nabla w'\right] k(w, w')~.
    \end{equation}
    We use a standard inverse multiquadratic kernel for the Hilbert space (preferred for KSD due to its polynomial decay for large distances that enhances the sensitivity to the tails of the distribution, thus providing stronger guarantees \cite{gorham2020measuringsamplequalitykernels}:
    \begin{equation}
        k(w,w')=\left(1+\|w-w'\|^2/D\right)^{-1/2}.
    \end{equation}
    with $D$ being the dimension of the samples. As this statistic is unbiased and computed on a finite-sample basis, the same caveat as for the energy statistic applies; negative values are possible and expected by random chance for very good fits.
\end{enumerate}

\begin{figure}[ht] 
  \centering
  \includegraphics[width=\textwidth]{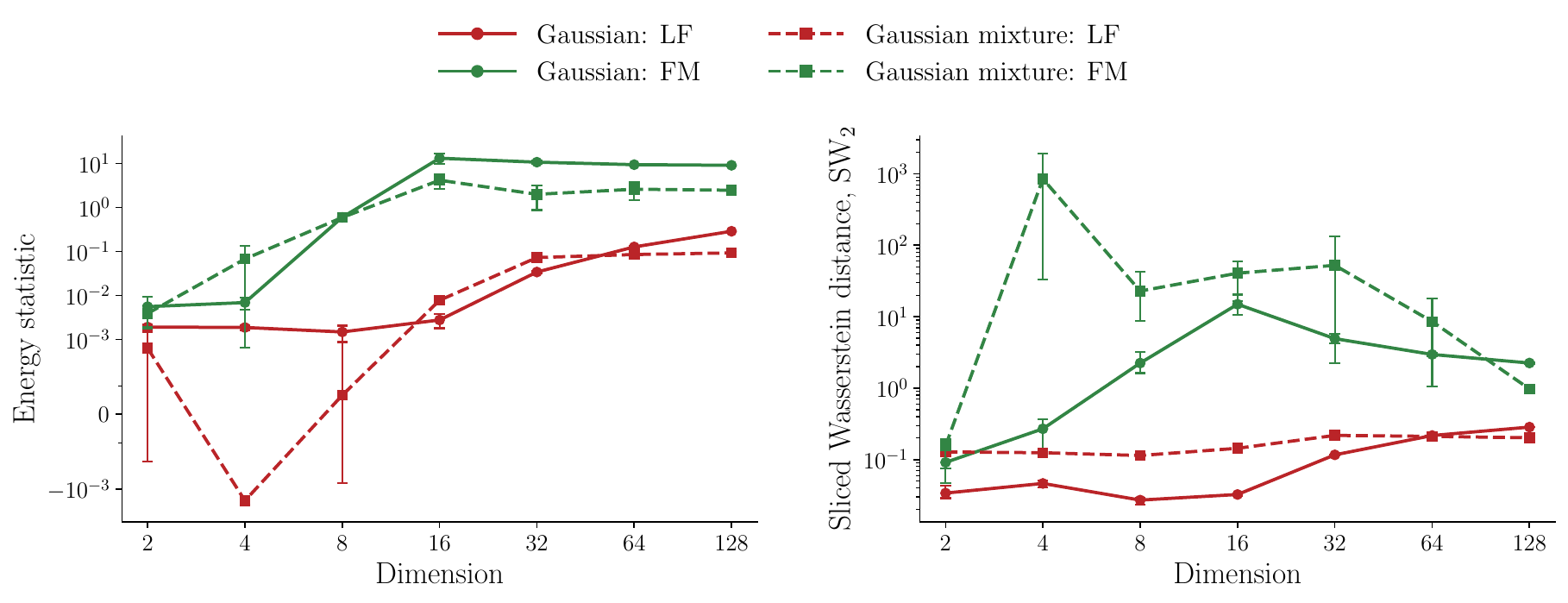} 
    \caption{\label{fig:exps:scaling_energy_wsd_gaussian_and_mixture}
    Accuracy of \texttt{linked flows} (red) and flow matching (green) as the dimension of the data increases, for the multivariate Gaussian (solid) and multivariate Gaussian mixture test (dashed) datasets. We plot the same statistics described in \cref{ssec:twodim}. We show the mean and standard deviation over 5 seeds. 
    }
\end{figure}

In \cref{fig:exps:scaling_energy_wsd_gaussian_and_mixture} we instead show the scaling for the same metrics introduced in \cref{ssec:twodim}, which can also be applied to the Gaussian mixture case. In this case the \texttt{linked flow} results consistently outperform the traditional flow matching results, even towards 128 dimensions where the cost matrix of \cref{eq:cost} starts to become an inefficient tracer of actual sample similarity and the resulting map becomes highly nontrivial. The performance gain in terms of these statistics is approximately one order of magnitude or more.

\subsubsection{Mid-dimensional posteriors}

\begin{figure}[!h] 
  \centering
  \includegraphics[width=\textwidth]{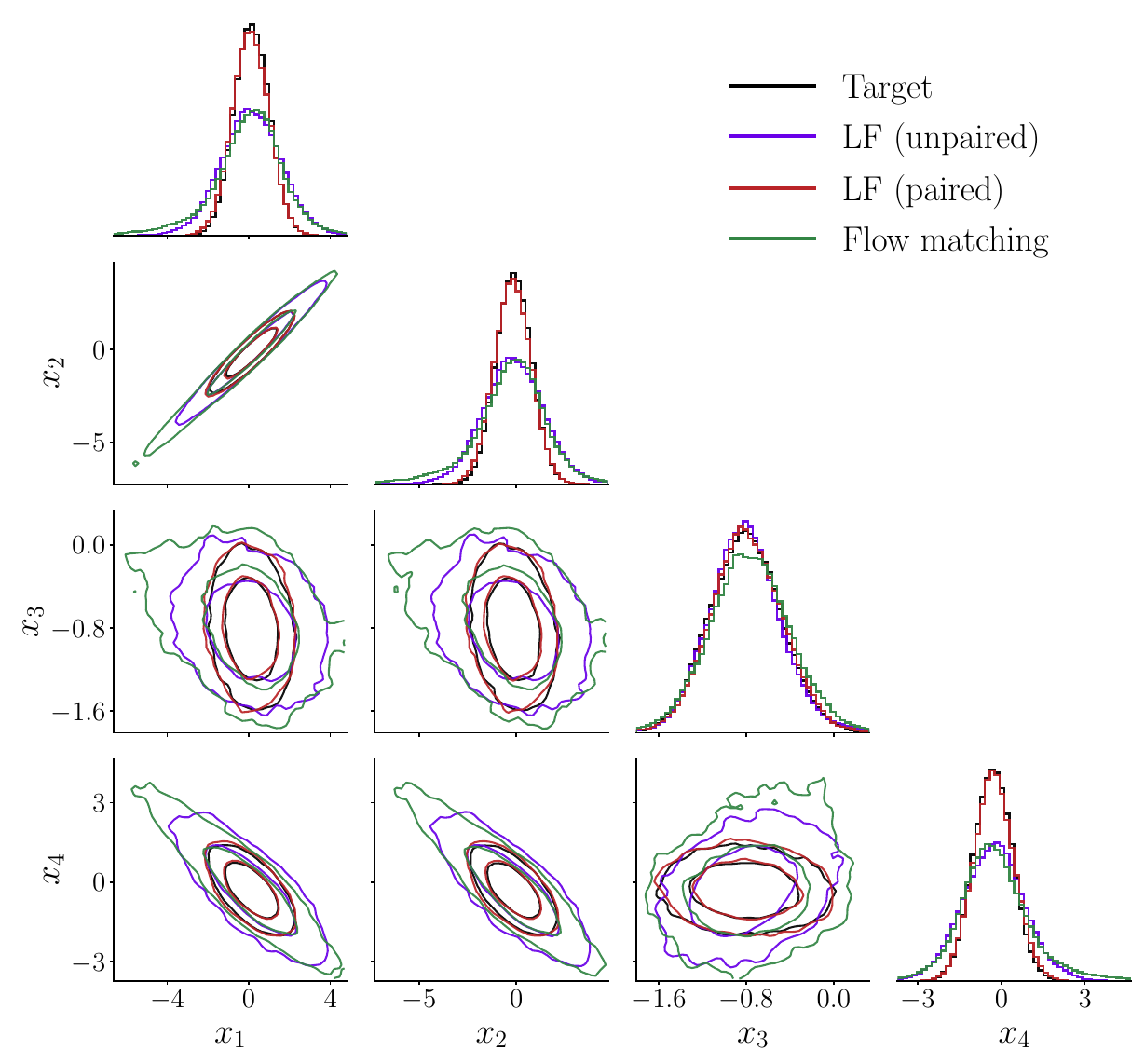} 
    \caption{\label{fig:exps:nd_gaussian}
        Triangle plot of distribution of test samples generated from \texttt{linked flow} with pairing (red) and without (purple) as well as flow matching (green). Each model was fit to samples drawn from a correlated Gaussian distribution (black, see \cref{ssec:scaling}). The models were fitted with the same architecture and training parameters. This plot displays the marginals over 4 of the 16 dimensions.
    }
\end{figure}

\begin{figure}[!h] 
  \centering
  \includegraphics[width=\textwidth]{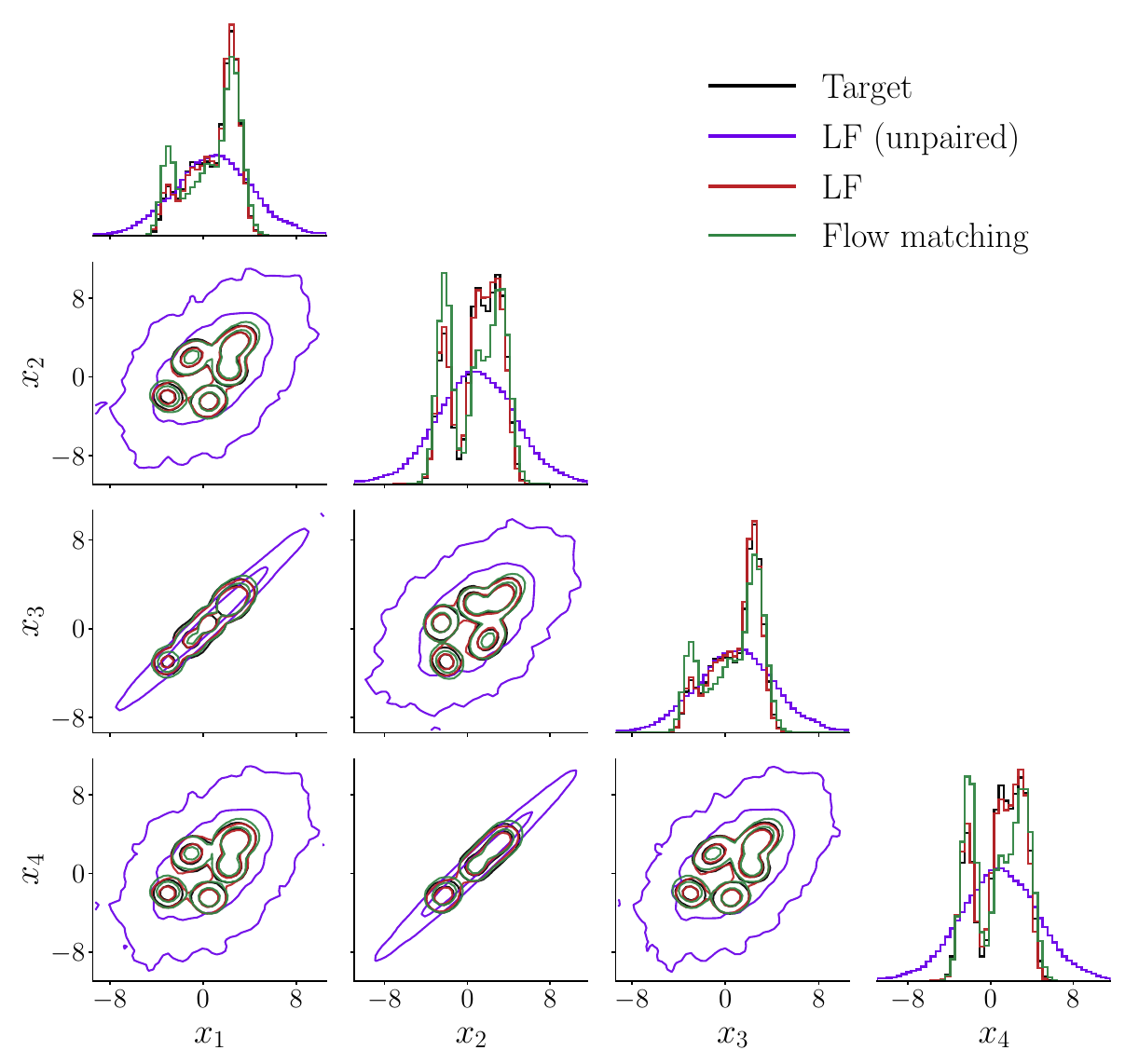} 
    \caption{\label{fig:exps:nd_multi}
        Triangle plot of test samples generated from \texttt{linked flow} with pairing (red) and without (purple) as well as flow matching (green). Each model was fit to samples drawn from a Gaussian mixture distribution (black, see \cref{ssec:scaling}). The models were fitted with the same architecture and training parameters. This plot displays the marginals over 4 of the 16 dimensions. 
    }
\end{figure}

In the 16-dimensional case, we visually compare our \texttt{linked flow} posteriors to flow matching ones to get an approximate feeling of how the numbers discussed above look like in the final marginalized triangle plots of the posterior sample distributions. This is shown in \cref{fig:exps:nd_gaussian} and \cref{fig:exps:nd_multi} for the Gaussian and non-Gaussian cases, respectively. We additionally show the linked flow results without source-target pairing for reference. Interestingly at this high dimensionality it shows comparable (and even slightly better) performance compared to Flow Matching in the Gaussian case, albeit failing dramatically for the non-Gaussian cases. This is the \enquote{blessing} of dimensionality described in \cref{ssec:highd} in action, but also highlights the limitation thereof. Overall, both \texttt{linked flow} and flow matching yield visually similar 2D posterior accuracy, with the 1D posterior densities often better matched with \texttt{linked flow}, which also remains much faster to sample.

\subsection{MNIST} \label{ssec:mnist}

\begin{figure}[!h] 
  \centering
  \includegraphics[width=\textwidth]{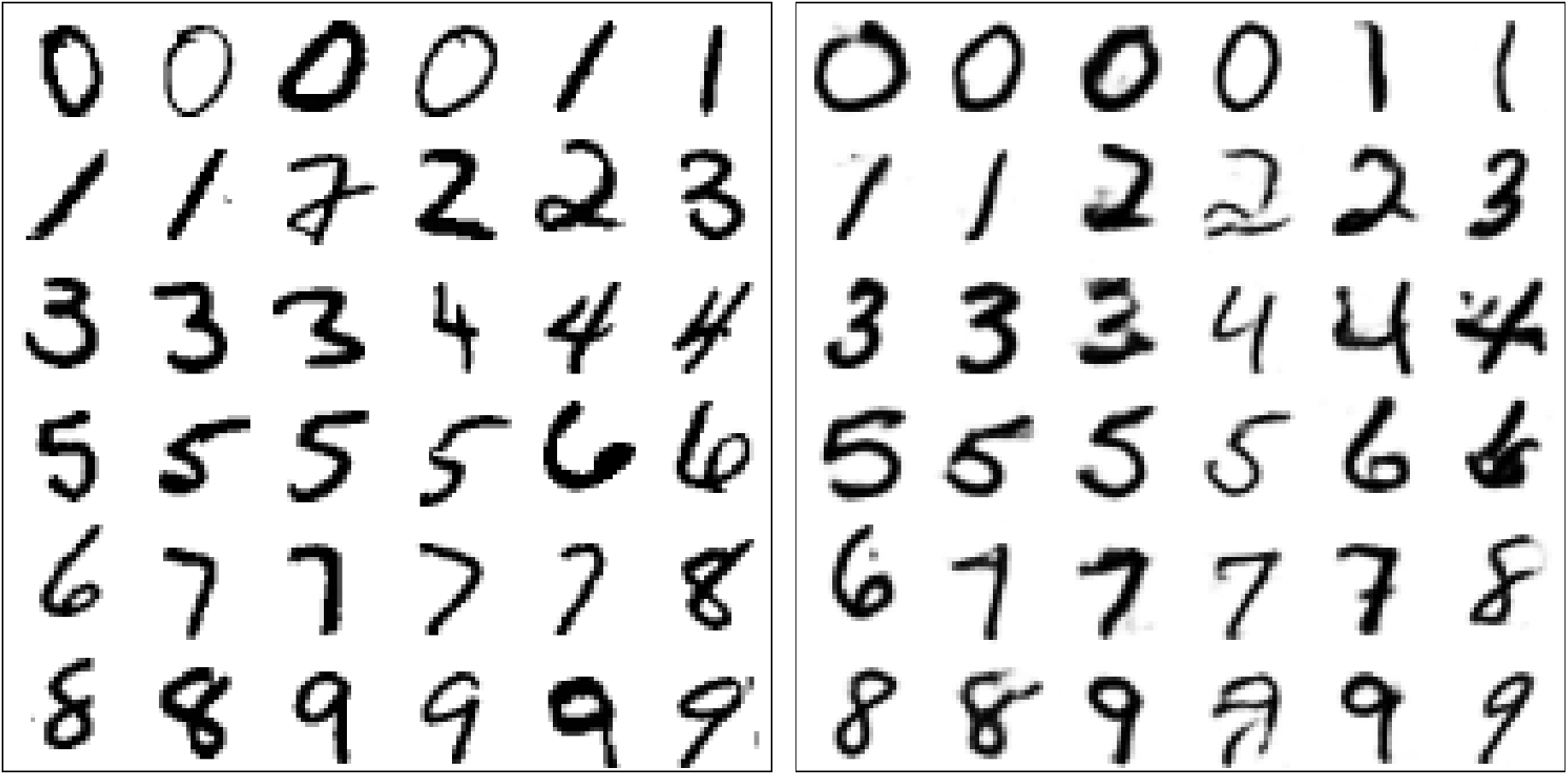} 
    \caption{
    Held-out MNIST images (left) and linked flow samples
    (right), generated in one forward pass. For display, fresh Gaussian inputs are generated conditional on the same class as test images shown if the left plot. Both panels use the same intensity range.
    }
    \label{fig:mnist_cost}
\end{figure}

\begin{figure}[!h] 
  \centering
  \includegraphics[width=\textwidth]{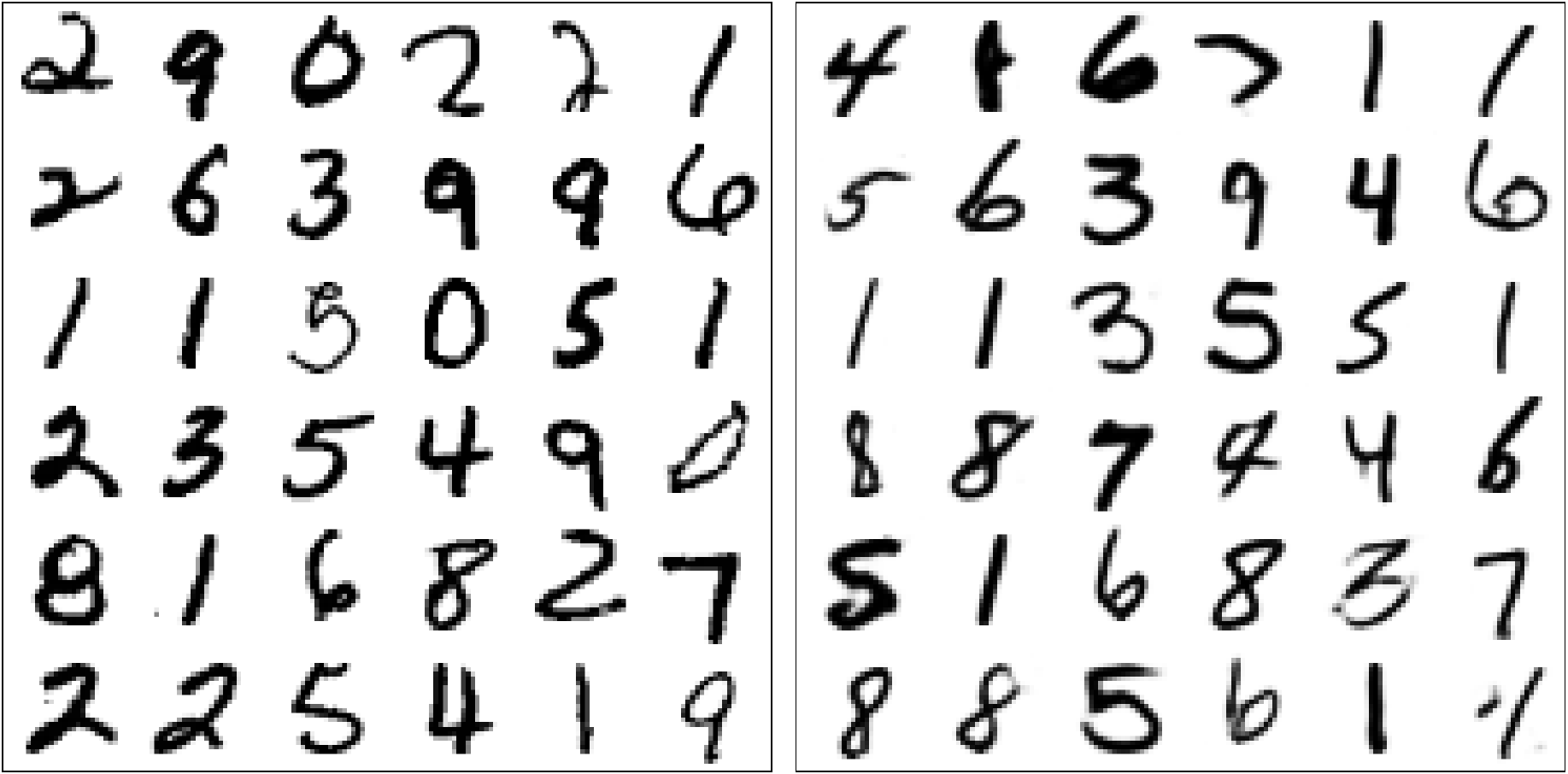} 
    \caption{
    Held-out MNIST images (left) and linked flow samples
    (right), generated in one forward pass. For display, fresh Gaussian inputs are sampled and mapped unconditionally to samples from the data distribution (samples of which are shown in the left plot). Here we use the a mixture distribution for the latent distribution, fitted with PPCA \citep{kruse2026simplifyingflowmatchingtransformations}. Both panels use the same intensity range.
    }
\label{fig:mnist_ppca}
\end{figure}

For the MNIST dataset we used the 60\,000 images with 80\%-20\% training-validation split, rescaled to [-1,1].
Due to the high dimensionality of this example, we show two possible sorting methodologies, without claiming these to be exhaustive. For the caveats on sorting in high dimensions, see \cref{ssec:highd,sec:limitations}. First, in \cref{fig:mnist_cost} we show the results based on the traditionally paired latent samples using the Euclidean cost distance matrix of \cref{eq:cost}, which is arguably not optimal in this case. This pairing was performed per digit class to reduce the number of samples to be sorted. Second, in \cref{fig:mnist_ppca} we also show results based on a pairing obtained through the use of a PPCA model for the base distribution from which we draw latent samples (to be paired). 

The PPCA latent distribution is obtained by fitting a $K$-dimensional Gaussian mixture via expectation-maximisation to the images in the training set. We used $K=20$ components. The latent samples are generated as
\begin{equation}
    z \sim \sum_{k=1}^K w_k \mathcal{N}(\mu_k, W_kW^T_k+\sigma_k^2 I_{x}),
\end{equation}
where $w_k$ is the $k$-th component weight, $\mu_k$ is its mean, $W_k \in \mathbb{R}^{784\times L}$ is its loading matrix ($L$ is the dimension of the PPCA latent factor space, which we set to $8$ here, \citealt{bishop}), $\sigma_k$ is a small noise variance, and $I_x$ is the identity matrix at the dimension of the data.

It should be noted that using the PPCA latent distribution as opposed to a standard Gaussian distribution does not impact density calculations since the PPCA model permits an analytic density estimate with efficient sampling. It also takes negligible time to fit compared to training the \texttt{linked flow} model.

\pagebreak[10]
In \cref{fig:mnist_cost} we show the case of conditional generation of the MNIST digits (with a separate pairing for each digit class), which is a comparatively simpler task, while in \cref{fig:mnist_ppca} we can even show decent performance in the unconditional generation of digits (with a single overall pairing). The figures are based only on input noise (and in the conditional case the digit classes). The right panel of each figure therefore shows novel generated samples (rather than reconstructions from test images).


\section{Limitations} \label{sec:limitations}

While in this first paper we have laid the groundwork for the new \texttt{linked flow} framework, there are some limitations of the current implementation to be investigated in the future. In this section we want to enumerate these and discuss possible future avenues of addressing them. We highlight, however, that the current implementation of the \texttt{linked flow} framework is already very efficient and accurate in its current range of applicability (as demonstrated in \cref{sec:experiments}). 

We expect that for neural posterior emulation tasks and simulation based inference applications the current framework will be largely sufficient, and plan to show such applications in future work. Yet, removing the remaining limitations of the current implementation of the framework will continue to be an important task to unlock new areas of application.

\subsection{Sorting larger numbers of samples}\label{ssec:lim:largeN}

The cost matrix of \cref{eq:cost} is an $N \times N$ matrix, with the runtime of the linear sum assignment problem scaling as $\mathcal{O}(N^3)$. The computation of the cost matrix can be done at comparatively negligible $\mathcal{O}(D N^2)$ cost, since $||x-z||^2 = ||x||^2 + ||z||^2 - 2 (x \cdot z)$ allows the multiplication of an $(N,D)$ matrix with a $(D,N)$ matrix along the smaller dimension. In total, the implementation in \cref{alg:main} has roughly $\mathcal{O}(N^3 + DN^2)$ time complexity and $\mathcal{O}(N^2+DN)$ memory complexity. Therefore, a very large number of samples with $\log_{10}(N) \gg 4$ can be inefficient to treat with this implementation. However, given the multitude of industry applications for optimal transport, there naturally exist many proposals for fast approximate methods in such cases. The range of possibilities is large, and we mention here just a few basic ones:
\begin{enumerate}
    \item Standard Auction Algorithms \cite{bertsekas1988auction} instead of linear sum assignments. While the worst-case complexity is $\mathcal{O}(N^3 \log N)$ in this case, the average-case complexity is often closer to $\mathcal{O}(N^2 \log N)$ for Euclidean cost matrices \cite{bertsekas2022auction}.
    \item Warm-starts based on Sinkhorn assignments \citep{cuturi2013sinkhorn} can further accelerate traditional linear assignment solvers
    \item Multiscale tree solvers can leverage spatial clustering of samples to build efficient \mbox{(KD-)tree} structures, whose assignment computations can be very fast, albeit only approximately optimal. These can also help overcome memory limitations.
    \item Sample summaries like the PPCA used in \cref{ssec:mnist}, which can be used to generate very approximate pairings.
\end{enumerate}
It is worth mentioning that in principle an optimal assignment is not required as long as the map $T$ that a given assignment corresponds to is easy to learn for a network. Therefore, even approximate methods can in principle be sufficient, though further testing and future work is required in such cases.

\subsection{Sorting in higher dimensions}\label{ssec:lim:highd}

\enlargethispage*{2em}
As mentioned in \cref{ssec:highd}, the Euclidean distance cost matrix of \cref{eq:cost} loses its intended benefits to the \texttt{linked flow} approach at very high dimensionality ($D \gg 1000$). The resulting mapping isn't necessarily straightforward, as the direction of the nearest sample becomes highly non-trivial to estimate in high dimensions. There are many approaches to defining better cost matrices to investigate in such cases, from cosine similarity over perceptual similarity scores (SSIM~\cite{Wang2004SSIM}, MS-SSIM~\cite{Wang2003MSSSIM}, LPIPS~\cite{Zhang2018LPIPS}) over Euclidean scores in compressed spaces (PCA~\cite{hotelling1933analysis}, CLIP~\cite{radford2021learning}, DINO~\cite{Caron2021DINO}), to compressed assignment approaches like PPCA~\citep{Tipping1999PPCA} employed in \cref{ssec:mnist}. The final choice is likely to depend on what kind of high-dimensional data is to be investigated, with token embeddings and images likely to require different scoring methods to establish easy-to-learn maps $T: z \to \hat{x}(z)$. Given the very wide range of possibilities, we leave deeper investigations of high-dimensional sorting to future studies.

Whilst an objective of future work is to scale linked flows to higher dimensions, in an SBI analysis it should be noted that without a computationally infeasible amount of simulations, the issue of high-dimensional density estimation persists. In fact, this problem dilutes the posterior constraints upon the physical parameters of a model being fit to the data \citep{Dodelson_2013, Homer2025}. It should be noted that the issue of fitting a model for data drawn from a high-dimensional PDF concerns the high-dimensionality of the covariance matrix (and its inverse), not just the potentially non-Gaussian shape of the PDF.

\subsection{Probability density estimation}\label{ssec:density}

While in \cref{sec:experiments} we show that density estimation can be performed quite decently with the given implementation, there are a two limitations/possible avenues worth discussing:

First, the density estimation \textit{a priori} requires to evaluate the Jacobian of the transformation over a sufficient grid/sampling $z_\mathrm{fine}$ in latent space, such that
\begin{equation}\label{eq:density}
    p(\hat{x}(z_\mathrm{fine})) = p(z_\mathrm{fine}) |\mathrm{det}J_T|
\end{equation}
can be computed, with $\hat{x}(z_\mathrm{fine})$ being the grid/sampling $z_\mathrm{fine}$ pushed through the forward map $T$ generated by the network. Any sufficiently accurate interpolation procedure can then be used to obtain $p(x)$ from $p(\hat{x}(z_\mathrm{fine}))$. This limitation of having to transform a latent sampling grid and then interpolate can be overcome by using a dual architecture where a network $g_\phi(x)$ is designed to invert the action of $u_\phi(z)$ and trained on the MSE reconstruction loss, such that the function $p(x)$ can be evaluated as $p(x) \approx p(g_\phi(x)) \left|\big[\mathrm{det} J_T\big]_{g_\phi(x)}\right|$ . Other options involve natively invertible architectures.

Second, for particularly multi-modal posterior distributions, there is \textit{a priori} nothing penalizing Jacobians that go to zero or become negative. This can of course be penalized simply by including a penalty term in the training that penalizes such caustics/ill-defined Jacobians. 

\subsection{Conditioning}\label{ssec:lim:cond}
Conditioning can certainly be performed with the current approach: simply concatenating the data $x$ and conditioning variables $\theta$ and training the \texttt{linked flow} on that yields a model for their joint distribution
\begin{equation}
    p(x, \theta) = p(\theta|x) p(x) = p(x|\theta) p(\theta)~,
\end{equation}
which can be converted into an estimate of the likelihood or posterior by simply fixing $x=x^\mathrm{obs}$, and dividing by $p(\theta)$ for the likelihood or $p(x)$ for the posterior. Usually $p(x)$ is not known in advance and therefore only a function proportional to the posterior is obtained; which can be normalized after the fact.

As discussed in \cref{ssec:density}, to obtain the density function where a pair $(x,\theta)$ can be input, an inverse network needs also to be trained to compute the mapping $(x,\theta) \to z$. Then the inverse network can simply be evaluated over a range of $\theta$ with fixed $x=x^\mathrm{obs}$, yielding the $z$ values corresponding to $(x^\mathrm{obs},\theta)$, for which the density estimation can then be performed using the Jacobian identity of \cref{eq:density}. We have checked that this can be done and yields reasonably accurate conditioned estimates.

\pagebreak[5]
It would be computationally more efficient if the sampling procedure itself could be conditional, such that directly the function $p(x|\theta)$ could be predicted, but so far no simple algorithm we have investigated does this at sufficient computational efficiency -- naive global sorting obscures underlying conditional structures, whereas conditional sorting is straightforward only when the conditioning variables are discrete class labels, and otherwise becomes computationally prohibitive. We stress, however, that the procedure outlined above is fully able to generate the proper conditional density distribution that can be sampled from, albeit at the cost of
\begin{enumerate}
    \item Requiring a model for the inverse mapping, or an invertible architecture
    \item Expanding the dimensionality of the density estimation space to the sum of dimensionalities of $x$ and $\theta$.
\end{enumerate}

\section{Conclusion} \label{sec:conclusions}

In this work we showed that solving the optimal transport problem between latent and data samples can allow one-step prediction of data samples from latent samples without the use of any intermediate flow variables or differential equation solving. This approach boasts superior performance compared to standard flow matching in terms of evaluation time (often faster by an order of magnitude), allowing also for more accurate density estimation. The resulting proposed algorithm is well suited for simulation based inference problems with moderate dimensionality ($D \lesssim 1000$). In high dimensions the standard Euclidean cost matrix used in the default formulation becomes an inefficient tracer of similarity, especially for images, see \cref{ssec:lim:highd} for proposals of how to circumvent this limitation. Within the targeted scope of simulation based inference applications, the advantages of our approach over traditional methods stand out. This makes our \enquote{linked flow} approach a suitable and potentially preferable solution in this context.

The main advantages of our method over traditional flow matching are caused by the elimination of the dynamics during training/sampling, which eliminates bias in the reconstruction from curved flow paths, resulting in the superior accuracy shown in \cref{sec:experiments}. Additionally, due to the single-step generation, the training and sampling require just a single network pass, with the required sorting at pre-training typically being a marginal overhead.

In a series of experiments we show that the linked flow algorithm presented in this work shows near-optimal performance in the one-dimensional case where the optimal solution is known, leading to near-indistinguishable goodness of fits to the target CDF in terms of Cramér-von Mises and Kolmogorov-Smirnov tests, as well as extremely precise density estimation (a factor of 17 times better than flow matching in one experiment), even in cases of rather difficult probability distributions. In two dimensions we show that the linked flow algorithm can generate samples that are nearly indistinguishable from the data samples, as quantified through $p$-value tests of energy distance and sliced Wasserstein distance statistics based on label permutation studies. This is true even for multi-modal and otherwise rather complicated posterior distributions, see \cref{fig:exps:2d}.

In higher dimensions we show that this property holds for correlated Gaussian and multi-modal distributions, and we show that the \texttt{linked flow} algorithm scales well with dimensionality, consistently outperforming flow matching by at least an order of magnitude both in speed and in any of the five adopted accuracy metrics.

Future research on linked flows will mainly aim in two directions; overcoming present limitations of the approach that are hindering applications in different areas (such as high dimensionality), and applying the approach within its current scope. In doing so, we anticipate our approach paving the way for faster, simpler, and more efficient neural posterior estimation and synthetic data generation.

\section*{Acknowledgements}
JH and NS thank Daniel Gruen and Kai Lehman for very interesting discussions which helped inspire this project. JH and NS acknowledge support from the Excellence Cluster ORIGINS which is funded by the Deutsche Forschungsgemeinschaft (DFG, German Research Foundation) under Germany’s Excellence Strategy - EXC-2094/2 - 390783311. NS is also thankful for funding through a Fraunhofer-Schwarzschild Fellowship at the LMU.

\bibliography{refs}
\bibliographystyle{tmlr}

\appendix
\crefalias{section}{appendix}
\crefalias{subsection}{appendix}

\section{Comparison with flow maps}\label[appendix]{app:flowmap}

In this section we present results from comparisons of linked flows and flow maps (and their various distillation schemes, c.f. \citealt{boffi2025buildconsistencymodellearning}). A flow map $\Psi_{s,t}(x_s)=x_t$ transports a point between between two times $s$ and $t$ on the reverse sampling path. Given the velocity field $v_t(\psi_t, t)$ at an instantaneous time $t$, the flow map is
\begin{equation}
    \Psi_{s,t}(x) = x + \int_s^t \mathrm{d}r\, v_r(\Psi_{s,r}(x), r),
\end{equation}
meaning that the flow map approximates the integrated marginal velocity. The instantaneous velocity $v_t$ is recovered in the limit of $s\rightarrow t$. However, the flow map must be distilled to ensure an accurate instantaneous velocity, and \citep{boffi2025buildconsistencymodellearning} provide three methods for doing so; the Lagrangian self-distillation (LSD), the Eulerian self-distillation (ESD) and the progressive self-distillation (PSD). These regularisation terms are minimsed as an additional term on top of the original flow matching loss, in order to ensure mapping from $s$ to $t$ (where $s<t$). In \cref{sec:flowmaptraining} we describe the details of training the flow maps (for each distillation) in this comparison.

\begin{figure}[p] 
  \centering
  \includegraphics[width=\textwidth]{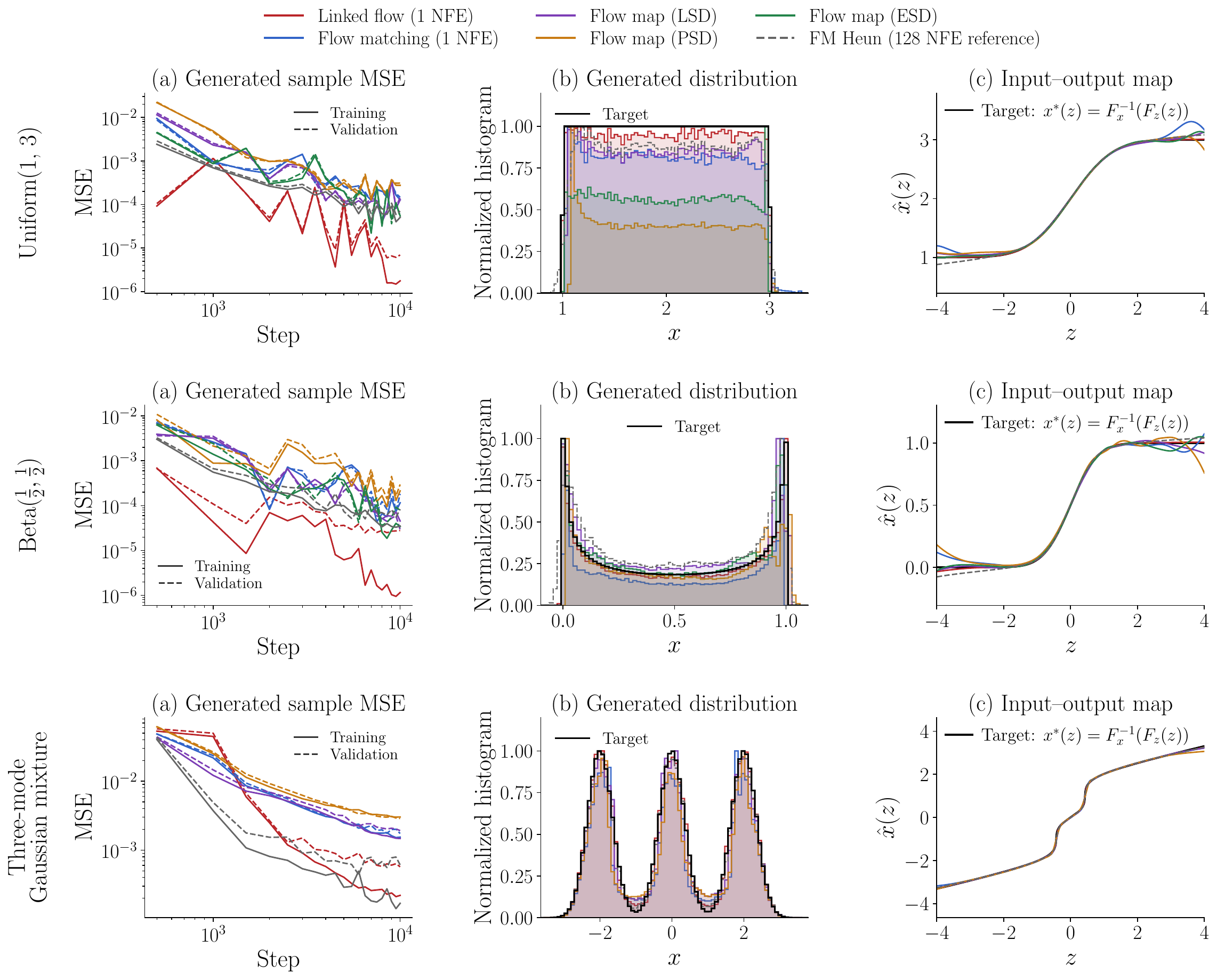}
  \caption{\label{fig:exps:flowmaps} Same as \cref{fig:exps:1d} but comparing LF and FM results to distilled flow maps instead, see \cref{sec:flowmaptraining} for a description of the employed algorithms.}
\end{figure}

In \cref{fig:exps:flowmaps} we show the results, in which we confirm that
\begin{itemize}
    \item The distilled flow maps in the one-dimensional case do not generally perform much better than the single-step flow matching result, except for the LSD normalized case, in which the performance is comparable to or slightly better than the reference 128-step flow matching result.
    \item The \texttt{linked flow} results remain superior in terms of final MSE on the generated samples (evident in the normalized histograms), correctly finding the closest to optimal transformation (evident in the Input-output maps).
\end{itemize}

\section{Training details}\label{app:impl}

Here we describe the training setup and architectures used for the experiments in the main body of the paper.

\subsection{One dimension}

The linked flow network is a fully connected multilayer perceptron (MLP) with 3 hidden layers of 128 units each, SiLU activations, and a residual output $T_\theta(z)=z+\mathrm{MLP}_\theta(z)$. It learns the transformation from source to target by minimising a mean squared error loss (between $\hat x(z)$ and $x$). The source-target pairing is obtained following \cref{eq:cost}. The main benchmark uses 100\,000 training pairs, batch size 256, and up to 20\,000 updates, with early stopping (based on the loss averaged over a validation set). The learning rate for the Adam optimiser follows a cosine decay from $2\times10^{-3}$ toward $10^{-4}$. \Cref{fig:introduction_figure,fig:exps:1d} uses the same architecture but 5\,000 pairs and 25\,000 updates.

\subsubsection{Flow map comparison}\label[appendix]{sec:flowmaptraining}

The one dimensional \emph{flow map} models also use 3 hidden layers of 128 hidden units with SiLU activations, but take the position and \emph{two} times, $(x,s,t)$, and predicts the updated position as $x_s = f_\theta(x_t,s,t)=x_t+(t-s) \cdot \mathrm{MLP}_\theta(x_t,s,t)$. The models are trained on 100\,000 samples for 10\,000 updates, with batch size 256, Adam optimiser with cosine learning rate decay from $10^{-3}$ to $10^{-4}$, and gradient-norm clipping at 1. The LSD, PSD, and ESD distillation variants for the flow maps each combine 75\% flow-matching loss with 25\% self-distillation loss.

\subsection{Two dimensions}

For the two dimensional experiments -- the results of which we show in \cref{fig:exps:2d,tab:two-dimensional-energy-test} -- we use a fully connected MLP with 4 hidden layers of 200 neurons, ELU activations, and two dimensions of input/output. Training uses 20\,000 pairs, paired according to \cref{eq:cost}, endpoint mean squared error, batch size 256, and 100\,000 updates. The optimizer is AdamW with weight decay $10^{-4}$, and cosine learning-rate decay from $10^{-3}$ to $10^{-5}$. The images use the final checkpoint from training.

\subsection{Dimensionality scaling}

For the dimensionality scaling test cases the linked flow model uses a fully connected MLP with three hidden layers (with 256 units each) and ELU activations. The flow matching comparison uses the same architecture with time appended as an additional input. For flow matching we use 128 Heun integration steps, requiring 256 velocity evaluations for a sampling path.
Each model trains on pools of 20\,000 source and target samples for 200\,000 AdamW updates, using batch size 256, learning rate $10^{-3}$, and weight decay $10^{-4}$. 

\subsection{MNIST}

The image generator was a U-Net with $10^6$ trainable parameters. Its input was a single-channel Gaussian noise image with a reshaped one-hot encoding for the class label conditioning (that was concatenated to the input noise image). We start with a 1x1 convolution to reach 32 channels, then 3x3 convolutions with periodic boundary conditions and stride two plus a factor two increase of channel number, leading to $28\times28$ with 32, $14\times 14$ with 64, and $7 \times 7$ with 128 channels images in the intermediate encoder layers, respectively. The activations were SiLU, and we used group normalization with 8 groups. The decoder uses the same architecture as the encoder in reverse, with simple upsampling replacing the strided convolutions. The final layer uses a $\tanh$ activation function for the normalized image.

We used Adam with a learning rate of $2\times10^{-4}$, batch size 64 and global gradient-norm clipping at 1.0. The models were trained for 200 epochs. In the unconditional case, we used 10 iterations of expectation-maximisation to obtain the PPCA model for the base distribution, which had $20$ components and a latent dimension of $8$.
\end{document}